\documentclass[letterpaper]{article} %
\usepackage{aaai2027}  %
\usepackage[hyphens]{url}  %
\usepackage{graphicx} %
\usepackage{natbib}  %
\usepackage{caption} %
\usepackage{algorithm}
\usepackage{algorithmic}
\usepackage{amsmath}
\usepackage{amsthm}
\usepackage{bm}
\usepackage{newfloat}
\usepackage{listings}
\DeclareCaptionStyle{ruled}{labelfont=normalfont,labelsep=colon,strut=off} %
\floatstyle{ruled}
\newfloat{listing}{tb}{lst}{}
\floatname{listing}{Listing}

\usepackage{booktabs}
\usepackage{multirow, makecell}
\usepackage{amsfonts}
\usepackage{capt-of,etoolbox}
\usepackage[table,dvipsnames]{xcolor}
\usepackage{subcaption}
\usepackage{enumitem}
\usepackage{pifont}
\usepackage{amssymb}
\usepackage{nicefrac} 
\usepackage[capitalize]{cleveref}

\newcommand{\x}[1]{\boldsymbol{x}_{#1}}

\newcommand{\xtilde}[1]{\tilde{\boldsymbol{x}}_{#1}}
\newcommand{\driftConst}[1]{f({#1})}
\newcommand{\diffConst}[1]{g({#1})}
\newcommand{\score}[2]{\nabla_{\x{t}} \log {#1}({#2})}

\newcommand{\alp}[1]{\alpha_{#1}}

\newcommand{\sig}[1]{\sigma_{#1}}

\newcommand{\snr}[1]{\text{SNR}_{#1}}
\newcommand{\dif}[1]{\text{d}{#1}}
\def\mathbi#1{\textbf{\em #1}}

\newcommand{\ddt}[1]{\frac{\text{d} {#1}}{\text{d}t}}

\newtheorem{proposition}{Proposition}

\newtheorem{theorem}{Theorem}

\title{What Limits Few-Step Diffusion Bridge Sampling?}
\author {
    Sankarshana Venugopal\textsuperscript{\rm 1},
    Mohammad Mostafavi\textsuperscript{\rm 2},
    Jonghyun Choi\textsuperscript{\rm 2}\corresponding
}
\affiliations {
    \textsuperscript{\rm 1}Independent Researcher, \textsuperscript{\rm 2}Seoul National University\\
    sankarshana.v@gmail.com, mostafavi.isfahani@gmail.com, jonghyunchoi@snu.ac.kr
}

\newcommand{\algcomment}[1]{%
    \hfill{\color{RoyalBlue}\small$\triangleright$~#1}%
}

\begin{document}

\maketitle

\begin{abstract}
Training-free samplers for diffusion bridge models differ
in the coordinate in which the denoiser is integrated
and where along each step it is evaluated.
Why one choice succeeds where another fails has not
been fully understood.
We analyze these samplers as approximations to one
weighted integral of the denoiser per step, whose
weighted measure is determined by the bridge dynamics
and prediction parametrization.
The coordinate, the interpolation basis, and the
evaluation nodes remain free.
This lets us examine each choice separately.
In DBMSolver's log-SNR coordinate, the quadratic
integration moment has no elementary closed form
but can be computed numerically.
In DBIM's coordinate $\log u$, every polynomial
moment is elementary and follows from a one-step
recurrence.
For the constant-mixing parametrizations considered,
the weight density is monotone in $u$, and
$\x{0}$-prediction places $78\%$ of its mass where
the denoiser shows under $9\%$ of its variation.
Node placement has a particularly large effect.
With the basis and moments held fixed, moving the
evaluation nodes increases FID by $40\%$ to $311\%$.
These results give High-Order Bridge Samplers (HOBS),
which use a single configuration across benchmarks.
At $8$ NFE, HOBS-3 reduces FID by $6.7\%$ to
$47.4\%$ relative to the stronger of DBIM-3 and
DBMSolver on each of four benchmarks.
HOBS-3 also achieves lower FID than our extension
of DBMSolver with numerically computed moments
on all four benchmarks.
\end{abstract}

\begin{links}
    \link{Code}{https://github.com/snumprlab/hobs}
    \link{Extended version}{https://github.com/snumprlab/hobs/blob/master/paper/HOBS_AAAI27_extended.pdf}
\end{links}

\begin{figure}[t!]
  \centering
  \includegraphics[width=0.35\textwidth]{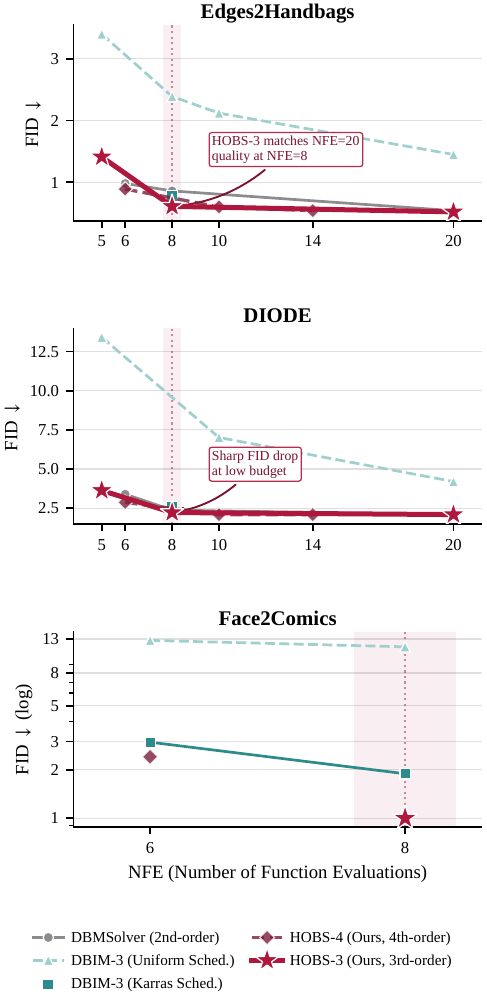}
  \caption{\textbf{Performance-budget frontier.} At $8$ NFE, HOBS-3 improves on both the second-order single-step (DBMSolver) and third-order multistep (DBIM-3) baselines. \Cref{sec:budgets} discusses the crossover below $6$ NFE.}
  \label{fig:teaser_frontier}
\end{figure}

\section{Introduction}
\label{sec:intro}

Image-to-Image (I2I) translation learns a map from an input image to a target output, covering tasks from restoration and colorization to style transfer and semantic reinterpretation~\citep{pix2pix,face2comics}. 
Diffusion-based methods have brought large gains in fidelity on these tasks~\citep{palette,i2sb}, and among them, Diffusion Bridge Models (DBMs)~\citep{ddbm} are notable for enabling translation between two \emph{arbitrary} image distributions by constructing a diffusion bridge between them.

DBMs inherit DMs' central practical difficulty: sampling requires many costly evaluations of the denoiser, and reducing that count without retraining is the problem training-free samplers address. 
They do so by treating sampling as the numerical integration of the Probability-Flow Bridge ODE. 

The samplers proposed so far differ in a way that is easy to state and hard to interpret: they integrate in different variables. 
DBIM~\citep{dbim} works in one variable and reaches third order by reusing evaluations across steps; DBMSolver (Venugopal et al. \citeyear{dbmsolver}) works in the log signal-to-noise ratio ($\lambda$) and uses a second-order rule. 
Whether the coordinate limits how far a single-step rule can be raised, and what DBIM's third order actually buys, have not been examined, because the two have not been compared on common ground.
The published comparison between them also confounds the solver with the step schedule: matching schedules leaves neither dominant (\Cref{sec:main-results}).

This work supplies that ground. Building on the semi-linear formulation of
DBMSolver and the integration coordinate of DBIM, we write the per-step update
of these samplers as a single \emph{weighted integral} of the denoiser specified by three numerical choices: the coordinate of
integration, the basis in which the denoiser is interpolated, and the nodes at
which it is evaluated. The weighted measure is not among them. It is determined by the network's output parametrization and preserved under rescaling of the state and changes of coordinate, which lets each remaining choice be examined on its own. The resulting sampler outperforms the strongest published method on four benchmarks at matched
cost (\Cref{fig:teaser_frontier}).
Our contributions are as follows.

\begin{itemize}[leftmargin=1.2em,itemsep=1pt,topsep=2pt]
\item \textbf{A common framework for diffusion bridge samplers.} We write the
      per-step updates of DBIM, DBMSolver and our sampler as one weighted integral, show that its weighted measure is fixed by the output parametrization, and isolate the coordinate, the basis and the nodes as the free choices (\Cref{sec:quadrature}).
\item \textbf{Elementary coefficients at every order.} We prove that in the
      log-SNR coordinate the quadratic moment has no elementary closed form, and that in the coordinate $\log u$ all moments are elementary and follow
      from a one-step recurrence (\Cref{sec:coordinate}).
\item \textbf{Node placement has a large effect.} With basis
      and weights held fixed, moving the evaluation nodes changes FID by $40\%$
      to $311\%$, and the placement at the weight's mass quantiles, which gives lower quadrature error on exact trajectories, produces worse samples
      (\Cref{sec:nodes}).
\item \textbf{HOBS, a high-order sampler with a single setting.} At $8$ NFE over
      three seeds, it improves FID by $6.7\%$ to $47.4\%$ over the strongest
      published sampler and by $3.2\%$ to $26.5\%$ over a third-order extension
      of DBMSolver (\Cref{sec:hobs,sec:experiments}).
\end{itemize}

\section{Preliminaries and Related Work}
\label{sec:background}

\subsection{Diffusion Bridge Models}
\label{sec:prelim-dbm}

A diffusion model transports data to a Gaussian prior and learns to reverse the process, which requires $p_T$ to be Gaussian and so excludes translation tasks whose source is another image distribution.
DBMs~\citep{ddbm} remove that restriction by conditioning the forward process, via Doob's $h$-transform, to terminate almost surely at a given $\x{T}$. 
The result is a diffusion \emph{bridge} between $\x{0}\sim p_0$ and $\x{T}\sim p_T$, whose reverse-time dynamics admit both a stochastic and a deterministic description. 
Sampling integrates the deterministic one, the Bridge PF ODE:
\begin{align}
\label{eq:bridge-ode}
\ddt{\x{t}} = & \, \driftConst{\x{t},t}
 - \tfrac12 \diffConst{t}^2 \, \score{p_t}{\x{t}\mid\x{T}}
 \notag \\
 & + \diffConst{t}^2 \, \score{p_t}{\x{T}\mid\x{t}},
\end{align}
in which the first score, $\score{p_t}{\x{t}\mid\x{T}}$, is learned and the second, $\score{p_t}{\x{T}\mid\x{t}}$, is available in closed form.
We write $\mathbi{D}_{\boldsymbol\theta}$ for the network's prediction of $\x{0}$, to which the learned score is equivalent by a change of variable, and $\alp{t},\sig{t}$ for the schedule coefficients, with $\snr{t}=\alp{t}^2/\sig{t}^2$.

Because the bridge is pinned at both ends, its marginal at time $t$ mixes the
two endpoints with noise rather than data with noise alone,
\begin{equation}
\label{eq:posterior}
\x{t} \;=\; a_t\,\x{T} \;+\; b_t\,\x{0} \;+\; c_t\,\boldsymbol{\epsilon}_t,
\quad \boldsymbol{\epsilon}_t\sim\mathcal{N}(\mathbf{0},\mathbi{I}),
\end{equation}

where, writing $r_t=\snr{T}/\snr{t}$, the schedule
coefficients are
$a_t=\frac{\alp{t}}{\alp{T}}r_t, \, b_t=\alp{t}(1-r_t), \, c_t=\sig{t}\sqrt{1-r_t}$.
We further define
$u_t=\sqrt{\snr{t}/\snr{T}-1}$, dropping the subscript
when the time is clear.

Replacing $\x{0}$ by $\mathbi{D}_{\boldsymbol\theta}(\x{T})$ in \cref{eq:posterior} gives the state after a single stochastic step from $\x{T}$,
\begin{equation}
\label{eq:ddbm_sde_soln}
\xtilde{t} = a_t\,\x{T} + b_t\,\mathbi{D}_{\boldsymbol\theta}(\x{T}) + c_t\,\boldsymbol{\epsilon}_t,
\end{equation}
which is how samplers initialize; \Cref{sec:hobs} explains why this first step must be stochastic.

\subsection{Training-Free Samplers}
\label{sec:prelim-samplers}

For unconditional diffusion, fast samplers exploit the semi-linear structure of the diffusion PF ODE, solving its linear part exactly with exponential integrators and approximating only the $\mathbi{D}_{\boldsymbol\theta}$ term (Hochbruck et al. \citeyear{expint}). 
DDIM (Song et al. \citeyear{ddim}) is the first-order instance; DPM-Solver++~\citep{dpmpp} and its relatives raise the order by interpolating the denoiser in the log-SNR coordinate. 
None of these applies directly to bridges, whose conditioning on $\x{T}$ changes the drift and invalidates the Gaussian-prior assumption (Venugopal et al. \citeyear{dbmsolver}).

For diffusion bridges, the Hybrid Heun sampler of DDBM~\citep{ddbm} alternates between stochastic Euler-Maruyama and deterministic Heun updates.
Two subsequent approaches, DBIM~\citep{dbim} and DBMSolver (Venugopal et al.~\citeyear{dbmsolver}), derive sampling updates by approximating a weighted integral of the denoiser.
DBIM integrates in a coordinate derived from the ratio
$b_t/c_t$ and constructs higher-order multistep rules
by reusing previous denoiser evaluations.
DBMSolver exploits the semi-linear structure of the
Bridge PF-ODE to derive a second-order single-step sampler in the log-SNR coordinate $\lambda=\log(\alp{t}/\sig{t})$.

Training-based alternatives, such as CDBM~\citep{cdbm} and IBMD~\citep{invbridge}, distill or fine-tune the bridge for few-step inference and can reach lower NFE, at the cost of an additional training run for every checkpoint.
Training-free samplers are preferable when that cost is not amortized: when checkpoints are updated or replaced often, when many tasks each have their own model, when compute for retraining is unavailable, or when inference volume is modest.
The two are complementary, since distillation itself relies on an ODE solver for the teacher.
\citet{zhang2025bridgedesign} unify and extend the design choices of diffusion bridge models, including training; we restrict attention to sampling from a fixed pretrained model.

\section{Bridge Sampling as Weighted Quadrature}
\label{sec:quadrature}

Training-free bridge samplers such as DBIM and DBMSolver
approximate a weighted integral of the denoiser at each step. 
We analyze this integral by separating
the weight, determined by the prediction parametrization
and bridge dynamics, from three numerical design choices:
the \textbf{integration coordinate}, \textbf{interpolation basis}, and
\textbf{evaluation nodes}. 
The weighted-integral representation follows the exponential-integrator view of DPM-Solver~\citep{dpm} and, for bridges, DBIM and DBMSolver; our contribution is the analysis of the free choices.
\Cref{sec:limits} examines how these affect few-step bridge sampling.

\subsection{Weighted Integral Formulation}
\label{sec:one-integral}

DBMSolver (Venugopal et al. \citeyear{dbmsolver}) exploits the semi-linear structure of the Bridge PF-ODE to derive sampling updates that require approximating only an integral of the denoiser.
Since $\x{T}$ is known throughout sampling, we can separate its contribution in \cref{eq:posterior} by introducing the state $z_t = \x{t} - a_t\x{T}$.
In an integration coordinate $\tau$, the resulting
Bridge PF-ODE takes the semi-linear form
\begin{equation}
\label{eq:semilinear}
\frac{\dif{z}}{\dif{\tau}} \;=\;
\underbrace{L(\tau)\,z}_{\text{linear part}}
\;+\;
\underbrace{N(\tau)\,\mathbf{P}_{\boldsymbol\theta}}_{\text{source}},
\end{equation}
where $\mathbf{P}_{\boldsymbol\theta}$ denotes the model prediction used for integration, and $L,N$ are scalar coefficients determined by the noise schedule and prediction parametrization.
For example, under $\x{0}$-prediction in the
coordinate $\lambda$,
$\mathbf{P}_{\boldsymbol\theta}
=\mathbi{D}_{\boldsymbol\theta}(\x{t},t,\x{T})$,
$L=\dif{\log c_t}/\dif{\lambda}$, and $N=\alp{t}$
(see the extended version).

The known contribution of $\x{T}$ is absorbed into $z$ and
integrated exactly, so only $\mathbf{P}_{\boldsymbol\theta}$ enters the quadrature below; the denoiser itself remains conditioned on $\x{T}$.

Exponential integrators solve the linear part exactly, while approximating the term involving the model prediction.
Applying variation of constants over a step $[\tau_a,\tau_b]$ gives $z_b=e^{\Lambda_b-\Lambda_a}z_a+J$, where
\begin{equation}
\label{eq:J}
J \;=\; \int_{\tau_a}^{\tau_b} W(\tau)\,\mathbf{P}_{\boldsymbol\theta}\,\dif{\tau},
\quad
W = e^{\Lambda_b-\Lambda}N,
\quad \Lambda'=L,
\end{equation}
where $\Lambda_a=\Lambda(\tau_a)$ and $\Lambda_b=\Lambda(\tau_b)$.

\subsection{Invariance of the Weighted Measure}
\label{sec:invariance}

In \cref{eq:J}, $W(\tau)$ is the density of the
weighted measure $\dif{\mu}=W(\tau)\,\dif{\tau}$.

\begin{proposition}[Invariance of the weighted measure]
\label{prop:invariance}

For a fixed prediction parametrization, rescaling the
state, $\tilde z=q(\tau)z$ with positive, continuously
differentiable $q$, multiplies $W$ by the constant
$q(\tau_b)$ and leaves its shape over the step unchanged.
This factor cancels upon recovering $z_b$.
Under a smooth increasing change of coordinate
$\tau\mapsto\zeta$, the weight density transforms as
$W_\zeta=W_\tau\,\dif{\tau}/\dif{\zeta}$, preserving
the weighted measure
$W_\zeta\,\dif{\zeta}=W_\tau\,\dif{\tau}$.
\end{proposition}

\noindent

Both results are proved in the extended version.
For example, under $\x{0}$-prediction, the weight density is constant in $u$ but exponential in $\tau=\log u$. 
Both represent the same weighted measure since $\dif{u}=e^\tau\dif{\tau}$. 
Linear interpolation in these coordinates generally
yields different approximations, as a linear function
$A+Bu$ becomes $A+Be^\tau$ in $\tau$.
Changing the prediction parametrization can change
$L$ and $N$, and hence the weighted measure, as examined in \Cref{sec:measure}.

\subsection{Comparison of Bridge Samplers}
\label{sec:triples}

With the prediction parametrization fixed, we can compare the per-step integration rules of existing samplers through their coordinate, basis, and evaluation nodes, as in \Cref{tab:triples}.

\begin{table}[t]
  \centering\small
  \resizebox{\columnwidth}{!}{
  \begin{tabular}{@{}llll@{}}
    \toprule
    Sampler & Coordinate & Basis & Nodes \\
    \midrule
    DBIM-1          & $\log u$ & Constant  & Current step \\
    DBIM-2          & $\log u$ & Linear    & Current $+$ $1$ previous \\
    DBIM-3          & $\log u$ & Quadratic & Current $+$ $2$ previous \\
    DBMSolver-2     & $\log (\alp{t}/\sig{t})$ & Linear & Current $+$ $1$ interior \\
    DBMSolver-3$^\dagger$ & $\log (\alp{t}/\sig{t})$ & Quadratic & Current $+$ $2$ interior \\
    \midrule
    HOBS-$k$ (ours) & $\log u$ & Degree $k-1$ & Current + $k - 1$ interior \\
    \bottomrule
  \end{tabular}
  }
\caption{\textbf{Comparison of bridge samplers.} All methods predict $\x{0}$ and share the same weighted measure. DBIM-2/3 reuse previous evaluations. $^\dagger$Our extension with numerically computed moments.}
  \label{tab:triples}
\end{table}

\paragraph{DBIM and HOBS share a coordinate.}
DBIM~\citep{dbim} integrates in
$\lambda_{\mathrm{DBIM}}=\log(b_t/c_t)$.
For the bridge in \cref{eq:posterior},
$b_t/c_t=\sqrt{\snr{t}-\snr{T}}=\sqrt{\snr{T}}\,u$.
Thus, $\lambda_{\mathrm{DBIM}}=\log u+\tfrac12\log\snr{T}$,
which differs from our integration coordinate by an
additive constant.

DBIM-3 and HOBS-3 each use three denoiser predictions
to fit a quadratic in this coordinate. Both evaluate
the denoiser at the start of the step. DBIM-3 reuses
the predictions from the two preceding steps once
they are available, whereas HOBS-3 evaluates the
denoiser at two intermediate states predicted within
the current step.
Reusing predictions allows DBIM-3 to take more steps
for a given evaluation budget. 
Nevertheless, at $8$ NFE with the Karras schedule, HOBS-3 achieves lower FID than DBIM-3 on all four benchmarks
(\Cref{tab:main}). 
We examine this trade-off in \Cref{sec:multistep}.

\section{What Limits Few-Step Bridge Sampling}
\label{sec:limits}

We first examine how the integration coordinate affects the computation of quadrature coefficients and how the prediction parametrization determines the weighted measure.
We then study node placement, the interpolation basis, and the step schedule.

\subsection{The Coordinate}
\label{sec:coordinate}

To approximate $J$ in \cref{eq:J}, we fit a polynomial to
the denoiser and integrate it term by term.
For a step starting at $s_a$ in coordinate $s$, the
$n^\text{th}$ \emph{moment} is the weighted integral of
$(s-s_a)^n/n!$.
For example, integrating a quadratic interpolant
requires the first three moments ($n=0,1,2$).
We ask which moments admit elementary closed forms.

\noindent

For $\x{0}$-prediction, the density in DBMSolver's $\lambda$ coordinate,

\begin{equation}
\label{eq:W-lambda}
W_\lambda(\lambda)\;\propto\;
\frac{e^{2\lambda}}{\sqrt{e^{2\lambda}-e^{2\lambda_T}}}
= e^{\lambda_T}\frac{\dif{u}}{\dif{\lambda}}.
\end{equation}
The square root arises from the noise coefficient $c_t$ in \cref{eq:posterior} (see the extended version).
The equality follows by differentiating $u^2=e^{2(\lambda-\lambda_T)}-1$. 
Thus, $W_\lambda(\lambda)\,\dif{\lambda} \propto\dif{u}$.
We absorb the common step-dependent factor into
the state update.
Since $\lambda=\lambda_T+\tfrac12\log(1+u^2)$,
the resulting moments are
\begin{equation}
\label{eq:phin-logpower}
\Phi^\lambda_n =
\frac{1}{2^n n!}\int_{u_a}^{u_b}
\left[\log\!\left(
\frac{1+u^2}{1+u_a^2}
\right)\right]^n\,\dif{u}.
\end{equation}
\begin{theorem}[Log-SNR moments]
\label{thm:lin}
The coefficients $\Phi^\lambda_0$ and $\Phi^\lambda_1$ are elementary functions of the step endpoints.
The quadratic moment $\Phi^\lambda_2$, however, is non-elementary and can be expressed using the dilogarithm $\mathrm{Li}_2$.
\end{theorem}
\noindent
\Cref{thm:lin} formalizes an observation in DBMSolver (Venugopal et al.~\citeyear{dbmsolver}).
The proof in the extended version reduces the quadratic case to the log-cosine integral \citep{lewin1981polylogarithms}.
Higher-order integration in $\lambda$ remains feasible, as those moments can be computed numerically in advance.

DBIM and HOBS use $\tau=\log u$ up to an additive constant (\Cref{sec:triples}).
Setting $v=\tau-\tau_a$ gives $\dif{u}=u_a e^v\,\dif{v}$, so each moment integrates a power of $v$ against an exponential.

\begin{theorem}[Moments in $\log u$]
\label{thm:allorders}
Defining $h:=\log(u_b/u_a)$, the moments $\Phi_n = (u_a / n!) \int_0^h e^v v^n \, \dif{v}$ are elementary for every $n\geq 0$.
For $n\geq 1$, they satisfy
\begin{equation}
\label{eq:phin-rec}
\Phi_n = \frac{u_b h^{n}}{n!}-\Phi_{n-1},
\qquad \Phi_0 = u_b-u_a .
\end{equation}
\end{theorem}

\noindent
Integration by parts gives \cref{eq:phin-rec}. 
Each additional moment requires one recurrence step, without special functions or numerical quadrature. The moments are therefore exact for any step boundaries, so the schedule can be changed without recomputing or tabulating coefficients, whereas moments in $\lambda$ beyond the first two must be obtained by numerical integration for each step. Elementarity is a property of the coefficients, not a guarantee of lower FID. The sampler's convergence order also depends on how it predicts intermediate states (\Cref{sec:hobs}).

\paragraph{Sampling accuracy.}
At $8$ NFE, HOBS-2 has higher FID than DBMSolver (also second-order) on all four benchmarks (\Cref{tab:main}).
Our extension, DBMSolver-3, fits a quadratic in $\lambda$ using three denoiser evaluations per interior step, with its moments computed numerically.
At the same budget and over three seeds, HOBS-3 achieves lower FID than DBMSolver-3 on all four benchmarks ($0.61/2.22/1.00/38.05$ against $0.63/2.34/1.36/39.68$ on E2H/DIODE/F2C/CelebAMask; \Cref{tab:main}), with wall-clock time within $2\%$.
This comparison reflects differences in both the coordinate and the stage updates, so it does not isolate the coordinate: we do not claim that $\log u$ is the most accurate coordinate, only that it is one in which every moment is elementary.

\subsection{The Parametrization}
\label{sec:measure}

We now fix the coordinate $u$ but vary the prediction target.
Consider a linear combination of the data and noise in
\Cref{eq:posterior}, $\mathbf{P}=w\x{0}+m\bm{\epsilon}_t$,
with constant coefficients $w>0$ and $m\leq 0$.
For this family, the weight density in \Cref{eq:J} takes
the form (see the extended version):
\begin{equation}
\label{eq:mobius}
W_u(u)\;\propto\;\frac{1}{(1-\nu u)^2},
\qquad \nu=\frac{m}{w}\,e^{\lambda_T}.
\end{equation}

\begin{proposition}[Monotonicity under constant mixing]
\label{prop:monotone}
The density in \cref{eq:mobius} is constant in $u$ when $m=0$ and strictly decreasing when $m<0$.
\end{proposition}

\noindent
Indeed, the derivative of $(1-\nu u)^{-2}$ is $2\nu/(1-\nu u)^3$, and $\nu\leq 0$.
Noise prediction is the limit $\nu\to-\infty$, in which $W_u\propto u^{-2}$ up to normalization.
Velocity prediction has a $u$-dependent mixing ratio and lies outside this family; \Cref{prop:monotone} does not cover it, and we examine its weight numerically in the extended version.

\paragraph{Weight and denoiser variation.}
For $\x{0}$-prediction ($w=1$, $m=0$), intervals of equal
length in $u$ receive equal weight.
Under our noise schedule, the low-noise region
$t<2\times10^{-3}$ spans $78\%$ of the sampled $u$-interval.
Yet on $128$-step reference trajectories, only $4.7\%$
to $8.1\%$ of the denoiser's total variation occurs
in this region (\Cref{tab:info}).

\begin{table}[t]
  \centering\small
  \begin{tabular}{lc}
    \toprule
    Quantity & Share in $t<2\times10^{-3}$ \\
    \midrule
    $\x{0}$ weight (analytic)          & $78\%$ \\
    $\bm{\epsilon}$ weight (analytic)  & $<0.1\%$ \\
    \midrule
    Denoiser variation, DIODE          & $4.7\%$ \\
    \phantom{Denoiser variation, }Edges2Handbags & $7.1\%$ \\
    \phantom{Denoiser variation, }Face2Comics    & $8.1\%$ \\
    \phantom{Denoiser variation, }CelebAMask-HQ  & $5.3\%$ \\
    \bottomrule
  \end{tabular}

  \caption{\textbf{Weight and denoiser variation at low noise.} We integrate $|W_u|$ to obtain weight shares. For total variation, we estimate $|\dif{\mathbi{D}_{\boldsymbol\theta}}/\dif{\tau}|$ elementwise by finite differences, average over $4096$ sampled pixel positions and the batch, and integrate over $\tau$.}
  \label{tab:info}
\end{table}

\subsection{The Nodes}
\label{sec:nodes}

\paragraph{Isolating the node choice.}
Node positions can be varied with everything else held fixed.
We compare two placements of the three denoiser evaluations in each interior step of HOBS-3.
Both rules fit a quadratic in $\tau=\log u$.
They evaluate the denoiser at fractions $0$, $0.30$, and $0.60$ of the step, measured in either $\lambda$ ($\lambda$-uniform) or $u$ ($u$-uniform).
The step boundaries and moments $\Phi_n$ are the same.
At $8$ NFE, switching from $\lambda$-uniform to $u$-uniform increases FID by $40\%$ to $311\%$, as reported in \Cref{tab:nodes}.
With $\lambda$-uniform nodes, HOBS-3 achieves lower FID than both DBIM-3 and DBMSolver on all four benchmarks.
With $u$-uniform nodes, its FID exceeds both baselines on all four (\Cref{tab:main}).

\begin{table}[t]
  \centering\small
  \begin{tabular}{lccc}
    \toprule
    \multirow{2}{*}{Benchmark} & \multicolumn{2}{c}{FID $(\downarrow)$} & \multirow{2}{*}{change} \\
    \cmidrule{2-3}
    & $\lambda$-uniform & $u$-uniform & \\
    \midrule
    Edges2Handbags & \textbf{0.61}  & 1.42  & $+133\%$ \\
    DIODE          & \textbf{2.22}  & 3.76  & $+69\%$  \\
    Face2Comics    & \textbf{1.00}  & 4.11  & $+311\%$ \\
    CelebAMask-HQ  & \textbf{38.14} & 53.52 & $+40\%$  \\
    \bottomrule
  \end{tabular}

  \caption{\textbf{Node placement in HOBS-3} at $8$ NFE
($\gamma=1$). Both rules interpolate in $\log u$.}
  \label{tab:nodes}
\end{table}

For example, consider the second interior step at $8$ NFE.
The $u$-uniform rule places both intermediate evaluations below $t=10^{-3}$.
Meanwhile, the $\lambda$-uniform rule places them at $t=8.0\times10^{-3}$ and $1.3\times10^{-3}$, keeping one outside the low-noise region of \Cref{tab:info}.

\paragraph{Quadrature error on recorded trajectories.}
The experiments in \Cref{tab:nodes} measure the effect of node placement on sample quality.
We next examine its effect on \textit{quadrature error} in isolation by evaluating the integration rules on denoiser trajectories.

We compare $\lambda$-uniform placement with \emph{weight-quantile placement}, where the nodes divide the step into intervals of equal weight.
For $\x{0}$-prediction, this corresponds to equal spacing in $u$ since the weight density is constant in this coordinate (\Cref{sec:measure}).

Using dense numerical quadrature as a reference, we measure the integration error on Face2Comics and CelebAMask-HQ for $k\in\{2,3\}$ and five mixing ratios $\nu$.
Weight-quantile placement yields smaller quadrature error in all $20$ settings, by up to $26\times$ (see the extended version).

\paragraph{Errors in intermediate states.}
The preceding quadrature experiment assumes that the state at each evaluation node is available.
During sampling, however, the solver must \emph{predict} these intermediate states.
Errors in these predictions can affect the denoiser values used to approximate the integral.

To investigate this effect, we revisit the two placement rules of \Cref{tab:nodes}.
Starting from the same initial state, we compare the predicted intermediate states of each rule against a $128$-step reference trajectory interpolated to the corresponding evaluation times.
On Edges2Handbags ($n = 256$) and DIODE ($n = 64$), the $u$-uniform rule incurs larger aggregate state errors on every sample, with a median error ratio of $2.0$ on both benchmarks.
The same trend holds when comparing errors at nearly matched evaluation times (see the extended version).
On Face2Comics ($n = 64$), however, the aggregate error favors $u$-uniform, and the errors at nearly matched evaluation times are comparable.

These findings suggest that quadrature error on recorded trajectories alone is insufficient to explain sampling accuracy.
Based on the FID results in \Cref{tab:nodes}, we adopt $\lambda$-uniform placement for HOBS.

\subsection{The Basis and the Schedule}
\label{sec:leftover}

\paragraph{The interpolation basis.}
The recurrence in \Cref{thm:allorders} allows us to integrate polynomials of arbitrary degree exactly in $\tau=\log u$.
However, few-step sampling requires approximating the denoiser over relatively wide intervals.
How well do low-degree polynomials capture its variation over these intervals?
To investigate this, we compare degree-$(k-1)$ polynomials with a $k$-dimensional basis constructed from the leading $k$ singular vectors of recorded denoiser trajectories.
This basis minimizes the squared reconstruction error on these trajectories.

The difference in quadrature error between the two bases increases with step width (see the extended version).
At the widest step considered ($\Delta\tau=3.18$), polynomials explain $97$-$98\%$ of the variance of $\mathbi{D}_{\boldsymbol\theta}$ on DIODE and Edges2Handbags, compared with $99\%$ for the fitted basis.

\paragraph{The step schedule.}
While node placement determines where the denoiser
is evaluated within each step, the schedule
determines the step boundaries.
Recall from \Cref{sec:measure} that the low-noise
region $t<2\times10^{-3}$ spans $78\%$ of the
sampled $u$-interval.
Consequently, spacing steps uniformly in $u$
concentrates evaluations in a region where
the denoiser exhibits relatively little variation.
We use the schedule of \citet{karrasedm} with
$\rho=7$ in our main comparisons.

\section{HOBS: High-Order Bridge Samplers}
\label{sec:hobs}

Building on the analysis in \Cref{sec:limits}, we propose HOBS-$k$, a training-free single-step sampler that uses $k$ fresh denoiser evaluations per interior step.
We evaluate the denoiser once at the start of the step and at $k-1$ intermediate states predicted within the step.
Following \Cref{sec:nodes}, we place the evaluation nodes in $\lambda$ and interpolate the denoiser using a degree-$(k-1)$ polynomial in $\tau=\log u$.
We then integrate this polynomial exactly using the moments of \Cref{thm:allorders}.

\paragraph{The update.}
Over a step from $t_a$ to $t_b$, write $u_a,u_b$ for the corresponding values of $u$ and $h = \log(u_b/u_a)$ for the step width in the integration coordinate. 

Writing $C_0,\dots,C_{k-1}$ for the derivatives of the fitted polynomial at $\tau_a$, the step is
\begin{equation}
\label{eq:hobs-update}
\xtilde{b} \;=\; A\,\xtilde{a} \;+\; B\,\x{T}
\;+\; P\sum_{n=0}^{k-1}\Phi_n\,C_n ,
\end{equation}
where $A,B,P$ are determined by the schedule coefficients in \cref{eq:posterior} as $A=\frac{c_{t_b}}{c_{t_a}}, \, B=a_{t_b}-A\,a_{t_a}, \text{ and } P=e^{\lambda_T}c_{t_b}$.
The moments $\Phi_n$ follow from \Cref{thm:allorders}.
Unrolling the recurrence gives the first four moments
\[
\begin{array}{ll}
\Phi_0 = u_b-u_a, &
\Phi_2 = u_b\!\left(\tfrac{h^2}{2}-h+1\right)-u_a, \\[2pt]
\Phi_1 = u_b(h-1)+u_a, &
\Phi_3 = u_b\!\left(\tfrac{h^3}{6}-\tfrac{h^2}{2}+h-1\right)+u_a.
\end{array}
\]
In our ablations, we introduce a scalar $\gamma$ that scales the terms with $n\geq 1$ in \cref{eq:hobs-update}. 
We use $\gamma=1$ unless otherwise specified.
We summarize the sampling procedure in \Cref{alg:hobs}.

\paragraph{Intermediate states.}
Let $s_1=t_a,\ldots,s_k$ denote the evaluation times,
$\xtilde{s_1}=\xtilde{a}$, and
$K_j=\mathbi{D}_{\boldsymbol\theta}(\xtilde{s_j},s_j,\x{T})$.
We predict each intermediate state by applying
\cref{eq:hobs-update} from $t_a$ to $s_j$ using
the preceding $j-1$ predictions.
For HOBS-3, this gives
\begin{align*}
\xtilde{s_2} &= E_2+P_2\Phi_{0,2}K_1,\\
\xtilde{s_3} &= E_3+P_3\left[
\Phi_{0,3}K_1+
\Phi_{1,3}\frac{K_2-K_1}{\tau_2-\tau_a}
\right],
\end{align*}
where $E_j=A_j\xtilde{a}+B_j\x{T}$,
$\tau_j=\log u_{s_j}$, and the subscript $j$
denotes coefficients and moments evaluated
with $t_b=s_j$.

\paragraph{Node ratios and convergence order.}
We place the evaluation nodes at fixed fractions
of the step in $\lambda$, such that $\lambda_{s_j}=\lambda_a+r_j(\lambda_b-\lambda_a)$ and $r_1=0$.
The interior node ratios are $0.5$ for $k=2$,
$(0.30,0.60)$ for $k=3$, and
$(0.25,0.50,0.75)$ for $k=4$, and are held
fixed.

Although HOBS-3 integrates the fitted quadratic exactly, its convergence order also depends on the accuracy of the predicted intermediate states.
For smooth nonlinear dynamics away from the endpoints, the interior rule with ratios $(0.30,0.60)$ is generally second-order, whereas $(1/3,2/3)$ satisfies the third-order accuracy condition (see the extended version).
We adopt $(0.30,0.60)$ because it achieves lower FID at $8$ NFE on all four benchmarks (\Cref{sec:ablations}).

\paragraph{The two endpoints.}
The first and last steps are handled separately.
At $t=T$, the bridge is pinned at $\x{T}$ and $c_T=0$, making the coefficient $A$ in \cref{eq:hobs-update} undefined.
Since $\x{T}$ alone does not determine the initial trajectory, we take the first step stochastically using \cref{eq:ddbm_sde_soln}, as in prior work.
For the final step from $t_1$ to $0$, we use a single Euler update of \cref{eq:bridge-ode}, following DBMSolver.

\paragraph{Cost.}
Each interior step spends $k$ evaluations and none is reused between steps.
With one for the initial condition and one for the terminal step, a run over $N$
time steps costs $\mathrm{NFE}=2+k(N-2)$. 

The attainable budgets are therefore $4,6,8,\dots$ for $k=2$, $5,8,11,\dots$ for $k=3$, and $6,10,14,\dots$ for $k=4$.

\begin{algorithm}[t!]
\caption{HOBS-$k$: A Training-free High-Order
Sampler for Diffusion Bridge Models}
\label{alg:hobs}
\begin{algorithmic}[1]

\STATE \textbf{Inputs:} Pretrained DBM
$\mathbi{D}_{\boldsymbol{\theta}}(\cdot)$,
conditioning image $\x{T}$, $k$ evaluations per
interior step, number of time steps $N$,
times $T=t_N>\cdots>t_1>t_0=0$,
node ratios $0=r_1<\cdots<r_k<1$.

\STATE \textbf{Initialization:} Sample
$\boldsymbol{z} \sim
\mathcal{N}(\mathbf{0}, \mathbi{I})$.

\STATE \textbf{Initial Stochastic Update:}
Compute $\xtilde{t_{N-1}}$ from $\x{T}$
using~\cref{eq:ddbm_sde_soln} with noise
$\boldsymbol{z}$.

\STATE \textbf{Subsequent Deterministic Refinement:}

\FOR{$i=N-1$ \textbf{down to} $1$}
\IF{$i > 1$}

\STATE $a \leftarrow t_i$, and $b \leftarrow t_{i-1}$.

\STATE Place $k$ nodes from $a$ to $b$ at the
log-SNR fractions $r_1,\dots,r_k$
\algcomment{$\lambda$-uniform placement,
\cref{sec:nodes}}

\STATE Evaluate $\mathbi{D}_{\boldsymbol{\theta}}$ at $\xtilde{a}$.

\FOR{$j=2,\ldots,k$}

\STATE Predict the state at node $j$ from
$\xtilde{a}$ using \cref{eq:hobs-update} with
the first $j-1$ predictions.
\algcomment{integrate up to $j$}

\STATE Evaluate $\mathbi{D}_{\boldsymbol{\theta}}$ at the predicted state.

\ENDFOR
\algcomment{$k$ evaluations, none reused}

\STATE Fit a degree-$(k\!-\!1)$ polynomial
through the $k$ values
\algcomment{in the coordinate $\tau=\log u$}

\STATE Compute $\xtilde{b}$ from $\xtilde{a}$
using~\cref{eq:hobs-update}
\algcomment{coefficients $\Phi_n$ from
\cref{thm:allorders}}

\ELSE

\STATE $\xtilde{0} \leftarrow$ Euler step of
\cref{eq:bridge-ode} from $t_1$ to $0$
\algcomment{final Euler update, \cref{sec:hobs}}

\ENDIF
\ENDFOR

\STATE \textbf{Output: $\xtilde{0}$}
\algcomment{final translated image}

\end{algorithmic}
\end{algorithm}

\section{Experiments and Results}
\label{sec:experiments}

We evaluate on four image-to-image benchmarks used by prior works: Edges2Handbags \citep{pix2pix}, DIODE \citep{diode}, Face2Comics
\citep{face2comics}, and CelebAMask-HQ \citep{celebamaskhq}, using the released checkpoints and the FID
protocol of \citet{ddbm}. 
We compare all samplers at matched NFE using the same codebase, noise schedule, and Karras scheduling rule ($\rho=7$).
We retain each sampler's terminal update.
DBMSolver and HOBS take a final Euler step to $t=0$, whereas DBIM-3 uses a first-order update to $t_{\min}=10^{-4}$.
HOBS uses $\gamma=1$ and the node
ratios of \Cref{sec:hobs} across all benchmarks, without per-benchmark tuning.
Additional results across random seeds, paired image
quality metrics, generation times, and qualitative
comparisons are provided in the extended material.

\subsection{Main comparison}
\label{sec:main-results}

\Cref{tab:main} reports FID at $8$ NFE against two baselines: DBMSolver's
second-order single-step sampler, and DBIM's third-order multistep sampler.

\paragraph{On the DBIM baseline.}
DBIM's published results use a uniform-$t$ schedule, under which their
third-order sampler reaches FID $2.39$ at $8$ NFE on Edges2Handbags. The
schedule is an independent design choice, so we re-run their sampler on the
schedule used throughout this paper, where the same budget gives $0.78$ --- a
factor of $3.1$. We use that stronger version as the baseline, and did not
modify their terminal step, which is in fact exact, so the baseline is favored
at the endpoint.
 
This is the confound noted in \Cref{sec:intro}: on their published setting
DBMSolver is the stronger of the two, whereas on a matched schedule neither
dominates --- DBIM-3 is better on Edges2Handbags and Face2Comics, DBMSolver on
DIODE and CelebAMask-HQ. We therefore compare against whichever is stronger on
each benchmark.

\begin{table}[t]
  \centering
  \resizebox{\columnwidth}{!}{
  \begin{tabular}{@{}lcccc@{}}
    \toprule
    Method & E2H & DIODE & F2C & CelebAMask \\
    \midrule
    DBIM-3        & \underline{0.78} & 2.58 & \underline{1.90} & 46.02 \\
    DBMSolver     & 0.86 & \underline{2.38} & 1.91 & \underline{41.23} \\
    \midrule
    DBMSolver-3 (ours) & 0.63 & 2.34 & 1.36 & 39.81 \\
    HOBS-2 (ours) & 0.99 & 2.58 & 2.04 & 44.48 \\
    HOBS-3 (ours) & \textbf{0.61} & \textbf{2.22} & \textbf{1.00} & \textbf{38.14} \\
    \bottomrule
  \end{tabular}
  }
  \caption{\textbf{FID at $\boldsymbol{8}$ NFE on the Karras schedule.}
  Underlining indicates the stronger published baseline on each benchmark.
  DBMSolver-3 is our extension of DBMSolver.
  }
  \label{tab:main}
\end{table}

HOBS-3 reduces FID by $6.7\%$ to $47.4\%$ relative to the stronger published baseline on each benchmark.
The largest improvement occurs on Face2Comics ($47.4\%$), and the smallest on DIODE ($6.7\%$).
HOBS-2, however, has higher FID than DBMSolver on all four benchmarks, by $6.8\%$ to $15.1\%$ (\Cref{sec:coordinate}).
However, HOBS-3 outperforms both DBMSolver and
its numerical extension, DBMSolver-3, on all four
benchmarks.
HOBS-3 also achieves lower LPIPS than DBMSolver-3
on all benchmarks (see extended materials).

\subsection{Single-Step vs.\ Multistep Sampling}
\label{sec:multistep}

HOBS-3 improves on DBIM-3 by $14.0\%$ to $47.4\%$
FID across the four benchmarks at $8$ NFE
(\Cref{tab:main}).
This may appear counterintuitive, since reusing
denoiser evaluations allows DBIM-3 to take more
steps at the same NFE budget.
At $8$ NFE, following the initial stochastic update,
DBIM-3 takes seven deterministic steps.
The first two use first- and second-order updates
to build the required history, and the final step
uses a first-order update, leaving four steps
that use the third-order rule.
HOBS-3 instead takes two interior steps with three
fresh evaluations each, followed by a Euler step.

Across the ten settings reported by \citet{dbim}
on E2H and DIODE, their third-order sampler
reduces FID by $0.0\%$ to $3.2\%$ over their
second-order one, a mean of $1.5\%$.
This suggests that increasing the order from
two to three provides only modest improvements
for DBIM in these settings.
The difference becomes particularly pronounced on
Face2Comics (\Cref{tab:sweep}).
Reducing the budget from $8$ to $6$ NFE increases
DBIM-3's FID from $1.90$ to $12.75$ ($6.7\times$),
while DBMSolver's increases from $1.91$ to $3.15$
($1.6\times$).
HOBS-4 achieves $2.41$ at $6$ NFE, a budget
that HOBS-3 cannot realize.

\subsection{Behavior Across Budgets}
\label{sec:budgets}

\Cref{tab:sweep} compares sampling performance across evaluation budgets on all four benchmarks.
At $5$ NFE, HOBS-3 achieves lower FID than DBIM-3 on all three benchmarks for which both are evaluated.
At $6$ NFE, HOBS-4 achieves lower FID than DBMSolver on Edges2Handbags, DIODE, and Face2Comics, but higher FID on CelebAMask-HQ.

Increasing $k$ allows a higher-degree interpolant,
but reduces the number of interior steps at a
fixed NFE budget.
For example, at $14$ NFE, HOBS-3 takes four
interior steps, whereas HOBS-4 takes three.
On Face2Comics, HOBS-3 achieves lower FID
($0.91$ vs.\ $1.01$), while HOBS-4 achieves
slightly better LPIPS, MSE, and SSIM
(extended materials).
We therefore use HOBS-3 as our default at $8$ NFEs.

\begin{table}[t]
  \centering\small
  \resizebox{\columnwidth}{!}{
  \begin{tabular}{@{}llccccc@{}}
    \toprule
    & \multirow{2}{*}{Method} & \multicolumn{5}{c}{NFE} \\
    \cmidrule(lr){3-7}
    & & $5$ & $6$ & $8$ & $10$ & $20$ \\
    \midrule
    \multirow{4}{*}{\rotatebox{90}{\scriptsize E2H}}
      & DBMSolver     & --- & 0.98 & 0.86 & \textbf{0.58} & 0.54 \\
      & DBIM-3        & 1.93 & 1.21 & 0.78 & 0.70 & 0.63 \\
      & HOBS-3 (ours) & \textbf{1.41} & --- & \textbf{0.61} & --- & \textbf{0.525} \\
      & HOBS-4 (ours) & --- & \textbf{0.89} & --- & 0.60 & --- \\
    \midrule
    \multirow{4}{*}{\rotatebox{90}{\scriptsize DIODE}}
      & DBMSolver     & --- & 3.39 & 2.38 & --- & \textbf{2.06} \\
      & DBIM-3        & 4.72 & 3.16 & 2.58 & 2.37 & 2.14 \\
      & HOBS-3 (ours) & \textbf{3.63} & --- & \textbf{2.22} & --- & 2.09 \\
      & HOBS-4 (ours) & --- & \textbf{2.87} & --- & \textbf{2.09} & --- \\
    \midrule
    \multirow{4}{*}{\rotatebox{90}{\scriptsize F2C}}
      & DBMSolver     & --- & 3.15 & 1.91 & --- & --- \\
      & DBIM-3        & --- & 12.75 & 1.90 & --- & --- \\
      & HOBS-3 (ours) & 3.73 & --- & \textbf{1.00} & --- & 0.88 \\
      & HOBS-4 (ours) & --- & \textbf{2.41} & --- & 1.05 & --- \\
    \midrule
    \multirow{4}{*}{\rotatebox{90}{\scriptsize CelebA}}
      & DBMSolver     & --- & \textbf{50.27} & 41.23 & 37.82 & 31.23 \\
      & DBIM-3        & 58.49 & 51.41 & 46.02 & 42.39 & 34.72 \\
      & HOBS-3 (ours) & \textbf{58.12} & --- & \textbf{38.14} & --- & \textbf{30.15} \\
      & HOBS-4 (ours) & --- & 51.49 & --- & \textbf{36.18} & --- \\
    \bottomrule
  \end{tabular}
  }
  \caption{\textbf{FID across evaluation budgets.}
  All HOBS entries use $\gamma=1$.
  Bold indicates the lowest FID.
  Dashes indicate unreported results, including budgets
  incompatible with $\mathrm{NFE}=2+k(N-2)$ for HOBS-$k$.
  }
  \label{tab:sweep}
\end{table}

\subsection{Ablations}
\label{sec:ablations}

We compare two choices of node ratios for each of
HOBS-2 and HOBS-3 at $8$ NFE with $\gamma=1$.
We select a single configuration for each sampler
and use it across all four benchmarks.
For HOBS-2, $r_2=0.5$ reduces FID by $2.0\%$
to $20.6\%$ relative to $r_2=0.6$.
For HOBS-3, $(r_2,r_3)=(0.30,0.60)$ reduces
FID by $0.9\%$ to $18.7\%$ relative to
$(1/3,2/3)$.
The latter result is consistent with the observation
in \Cref{sec:nodes} that earlier evaluations within
a step can improve sampling accuracy.
Since each selected configuration achieves lower
FID on every benchmark, excluding any one benchmark
from the selection leaves both choices unchanged.
The extended materials provide the full ablation
results.

\section{Conclusion and Limitations}
\label{sec:conclusion}

We formulate training-free diffusion bridge sampling
as weighted quadrature and analyze how the integration
coordinate, interpolation basis, and evaluation nodes
affect few-step sampling.
Our analysis motivates HOBS, which interpolates the
denoiser in $\log u$, where polynomial moments admit
elementary closed forms at every degree, and places
its evaluation nodes in the log-SNR coordinate.
At $8$ NFE, HOBS-3 reduces FID by $6.7\%$ to
$47.4\%$ relative to the stronger of DBIM-3 and
DBMSolver across four I2I benchmarks.

Although our experiments are limited to I2I
translation, the formulation extends to
affine Gaussian bridges with the semi-linear
structure of \cref{eq:semilinear}.
The effect of node placement also remains only
partially understood.
On Edges2Handbags and DIODE, the $u$-uniform
placement increases both intermediate-state
prediction errors and FID.
On Face2Comics, however, the two placements yield
similar prediction errors,
yet switching from $\lambda$-uniform to $u$-uniform
placement increases FID by $311\%$
(\Cref{sec:nodes}).

\section*{Acknowledgments}
This work was partly supported by the IITP grants (RS-2026-25507282, RS-2026-25518317, RS-2026-25621677, RS-2021-II211343 (SNU AI), RS-2025-25442338 (AI Star Fellowship-SNU), 26-InnoCORE-01) funded by the Korea government (MSIT), a grant (RS-2025-25462891 (US-KOR BARI)) funded by MOTIR and the BK21 FOUR program, SNU in 2025.

\bigskip

\bibliography{aaai2027}

\end{document}


\maketitle

\appendix

\section{Invariance of the Weighted Measure}
\label{app:invariance}

\paragraph{Rescaling the state.}
Let $\tilde z=q(\tau)z$ in Equation~(4) of the main paper. Differentiating,
\[
\frac{d\tilde z}{d\tau}=q'z+qz'
 =\frac{q'}{q}\tilde z+q\big(Lz+N\mathbf{P}_\theta\big)
 =\Big(L+\frac{q'}{q}\Big)\tilde z+\big(qN\big)\mathbf{P}_\theta ,
\]
so $L\mapsto L+q'/q$ and $N\mapsto qN$, whence
$\Lambda\mapsto\Lambda+\log q$. The weight becomes
\[
e^{(\Lambda_b+\log q_b)-(\Lambda+\log q)}\,(qN)
=\frac{q_b}{q}\,e^{\Lambda_b-\Lambda}\,qN
=q_b\,W,
\]
where $q_b=q(\tau_b)$ is constant over the step.
Thus, rescaling the state preserves the shape of the weight density. 
The factor $q_b$ cancels when we recover $z_b=\tilde{z}_b/q_b$.

\paragraph{Changing the coordinate.}
Under a smooth increasing change of coordinate $\tau\mapsto\zeta$, the chain rule gives
\[
L_\zeta=L_\tau\frac{\dif{\tau}}{\dif{\zeta}},
\qquad
N_\zeta=N_\tau\frac{\dif{\tau}}{\dif{\zeta}}.
\]
Since $L_\zeta\,\dif{\zeta}=L_\tau\,\dif{\tau}$, the exponential factor in Equation~(5) of the main paper is unchanged.
The weight density therefore transforms as
\[
W_\zeta=W_\tau\frac{\dif{\tau}}{\dif{\zeta}},
\qquad
W_\zeta\,\dif{\zeta}=W_\tau\,\dif{\tau}.
\]
Thus, the weighted measure is preserved.

\section{The Weight in the Log-SNR Coordinate}
\label{app:lambda-weight}

We derive the weight density in Equation~(6) of the main
paper under $\x{0}$-prediction.
Recall from Section~3.1 that
$z_t=\x{t}-a_t\x{T}$, and write
$r_t=\snr{T}/\snr{t}=e^{2(\lambda_T-\lambda)}$.

For the linear diffusion underlying the bridge,
the drift and diffusion coefficients satisfy
\[
\driftConst{\x{t},t}
=\frac{\dot{\alpha}_t}{\alpha_t}\x{t},
\qquad
\diffConst{t}^2=-2\sigma_t^2\dot{\lambda},
\]
where dots denote differentiation with respect to $t$.

Using the Gaussian bridge marginal in Equation~(2)
and the forward transition density, the two
scores in Equation~(1) are
\begin{align*}
\score{p_t}{\x{t}\mid\x{T}}
&\approx
\frac{b_t\mathbi{D}_{\boldsymbol\theta}-z_t}{c_t^2},
\\
\score{p_t}{\x{T}\mid\x{t}}
&=
\frac{a_t\x{T}-r_t\x{t}}{c_t^2},
\end{align*}
where
$\mathbi{D}_{\boldsymbol\theta}
=\mathbi{D}_{\boldsymbol\theta}(\x{t},t,\x{T})$.

Substituting these expressions into Equation~(1)
and differentiating $z_t$ with respect to
$\lambda$, the terms proportional to $\x{T}$
cancel, giving
\begin{equation}
\label{eq:L-lambda}
\frac{\dif{z_t}}{\dif{\lambda}}
=
\underbrace{\left(
\frac{\dif{\log\sigma_t}}{\dif{\lambda}}
+\frac{r_t}{1-r_t}
\right)}_{L(\lambda)}z_t
+
\underbrace{\alpha_t}_{N(\lambda)}
\mathbi{D}_{\boldsymbol\theta}.
\end{equation}

Since $c_t=\sigma_t\sqrt{1-r_t}$, we have $L(\lambda)=\dif{\log c_t}/\dif{\lambda}$ and hence $\Lambda(\lambda)=\log c_t$.
Substituting into Equation~(5) yields
\begin{align*}
W_\lambda(\lambda)
&= e^{\Lambda_b-\Lambda}N(\lambda)\\
&= c_{t_b}\frac{\alpha_t}{c_t}\\
&= c_{t_b}\frac{e^{2\lambda}} {\sqrt{e^{2\lambda}-e^{2\lambda_T}}}\\
&= c_{t_b}e^{\lambda_T} \frac{\dif{u}}{\dif{\lambda}}.
\end{align*}
Thus, $W_\lambda(\lambda)\,\dif{\lambda}=P\,\dif{u}$, where $P=c_{t_b}e^{\lambda_T}$ is precisely the coefficient in Equation~(10) of the main paper.

\section{Proof of Theorem~1}
\label{app:lin}

\begin{proof}
Starting from Eq.~(7) of the main paper, define
\[
\delta(u)=\lambda-\lambda_a
=\frac{1}{2}\log\!\left(
\frac{1+u^2}{1+u_a^2}
\right),
\]
so that the moments are
\[
\Phi^\lambda_n
=\frac{1}{n!}\int_{u_a}^{u_b}
\delta(u)^n\,\dif{u}.
\]

Since $\delta(u_a)=0$ and
$\delta'(u)=u/(1+u^2)$,
the first two moments follow directly by integration
by parts:
\begin{align}
\Phi^\lambda_0 &= u_b-u_a, \notag\\
\Phi^\lambda_1 &= u_b\delta(u_b)-\Phi^\lambda_0
+\arctan u_b-\arctan u_a.
\label{eq:n01}
\end{align}
Both are elementary functions of the step endpoints.

For the quadratic moment, integration by parts gives
\begin{align}
\Phi^\lambda_2
&=\frac{u_b}{2}\delta(u_b)^2
-\int_{u_a}^{u_b}
\frac{u^2\delta(u)}{1+u^2}\,\dif{u}
\notag\\
&=\frac{u_b}{2}\delta(u_b)^2-\Phi^\lambda_1
+\int_{u_a}^{u_b}
\frac{\delta(u)}{1+u^2}\,\dif{u}.
\label{eq:n2-reduce}
\end{align}

The first two terms are elementary.
To evaluate the remaining integral, substitute
$u=\tan\theta$, with
$\theta_a=\arctan u_a$ and $\theta_b=\arctan u_b$.
Then
\[
\int_{u_a}^{u_b}\frac{\delta(u)}{1+u^2}\,\dif{u}
=
\int_{\theta_a}^{\theta_b}
\log\!\left(\frac{\cos\theta_a}{\cos\theta}\right)
\dif{\theta}.
\]
For fixed $\theta_a$, this reduces to the
log-cosine integral
\citep{lewin1981polylogarithms}.

For $0\leq\theta<\pi/2$, let $z=-e^{2i\theta}$.
Since
$\log(\cos\theta)=\log(1-z)-\log 2-i\theta$,
we obtain, up to an additive constant,
\[
\int\log(\cos\theta)\,\dif{\theta}
=
\frac{i}{2}\mathrm{Li}_2(z)
-\theta\log 2-\frac{i}{2}\theta^2.
\]

The dilogarithm is non-elementary
\citep{zagier2007dilogarithm}.
Since the substitution admits the elementary inverse
$\theta=\log(-z)/(2i)$, an elementary antiderivative
of $\log(\cos\theta)$ would yield an elementary
expression for $\mathrm{Li}_2(z)$.
Thus, $\Phi^\lambda_2$ is non-elementary as a
function of the step endpoints and can be expressed
using the dilogarithm.
\end{proof}

\section{Extending DBMSolver to Quadratic Interpolation}
\label{app:dbmsolver3}

Theorem~1 establishes that the quadratic moment in
the log-SNR coordinate $\lambda$ has no elementary
closed form. However, the moments in Equation~(7)
of the main paper can be computed numerically for
any given step schedule.
We use this observation to extend DBMSolver to
quadratic interpolation, yielding DBMSolver-3.

\paragraph{Numerical computation of the moments.}
We compute $\Phi^\lambda_0=u_b-u_a$ analytically
and evaluate $\Phi^\lambda_1$ and $\Phi^\lambda_2$
using $64$-point Gauss--Legendre quadrature in $u$
with double-precision arithmetic.
These scalar coefficients depend only on the step
endpoints and can therefore be precomputed and
reused across samples.
Their computation requires no additional
denoiser evaluations.

\paragraph{Intermediate states.}
As in HOBS-3, we evaluate the denoiser at fractions
$r_1=0$, $r_2=0.30$, and $r_3=0.60$ of each
interior step in $\lambda$.
Using the notation of Section~5, the intermediate
states are
\begin{align*}
\xtilde{s_2}
&= E_2+P_2\Phi^\lambda_{0,2}K_1,\\
\xtilde{s_3}
&= E_3+P_3\left[
\Phi^\lambda_{0,3}K_1+
\kappa\Phi^\lambda_{1,3}
\frac{K_2-K_1}{\lambda_{s_2}-\lambda_a}
\right],
\end{align*}
where $\Phi^\lambda_{n,j}$ denotes the moment
in Equation~(7) evaluated from $t_a$ to $s_j$.
The factor
\[
\kappa=
\frac{2(r_3-r_2)}{r_3(2-3r_2)}
\]
corrects the third-stage predictor to satisfy
the third-order accuracy condition for smooth
interior dynamics.
For the chosen ratios, $\kappa=10/11$.

\paragraph{The update.}
We fit a quadratic polynomial in $\lambda$ through
the three denoiser predictions $K_1,K_2,K_3$.
Writing $C^\lambda_n$ for its $n$th derivative
at $\lambda_a$, the update is
\[
\xtilde{b}
=A\xtilde{a}+B\x{T}
+P\sum_{n=0}^{2}\Phi^\lambda_n C^\lambda_n,
\]
where $A,B,P$ are the same schedule-dependent
coefficients as in Equation~(10) of the main paper.
We retain the stochastic initialization and
final Euler step described in Section~5.

DBMSolver-3 and HOBS-3 therefore use the same
evaluation times and number of denoiser calls,
but differ in the interpolation coordinate and
the third-stage predictor.

\section{Proof of Theorem~2}
\label{app:allorders}

\begin{proof}
Recall that in the coordinate $\tau=\log u$,
setting $v=\tau-\tau_a$ and $h=\log(u_b/u_a)$
gives
\[
\Phi_n=\frac{u_a}{n!}\int_0^h e^v v^n\,\dif{v}.
\]
For $n=0$, we obtain
$\Phi_0=u_a(e^h-1)=u_b-u_a$.
For $n\geq 1$, integration by parts gives
\begin{align*}
\Phi_n
&=\frac{u_a e^h h^n}{n!}
-\frac{u_a}{(n-1)!}
\int_0^h e^v v^{n-1}\,\dif{v}\\
&=\frac{u_b h^n}{n!}-\Phi_{n-1},
\end{align*}
which yields Equation~(8) of the main paper.

Unrolling the recurrence gives
\begin{equation}
\label{eq:phin-closed}
\Phi_n =
u_b\sum_{j=0}^{n}
\frac{(-1)^{n-j}h^j}{j!}
+(-1)^{n+1}u_a.
\end{equation}
Hence, every moment is an elementary function
of the step endpoints.
\end{proof}

\section{The Weight under Constant Mixing}
\label{app:xT}

We derive Equation~(9) of the main paper for the
prediction parametrizations considered in
Section~4.2.

\paragraph{Rescaling the state.}
Recall from Section~3.1 that
$z_t=\x{t}-a_t\x{T}$.
Introducing the rescaled state
\[
y=\frac{z_t}{e^{\lambda_T}c_t},
\]
and using $b_t/c_t=e^{\lambda_T}u$,
Equation~(2) of the main paper becomes
\begin{equation}
\label{eq:y-posterior}
y=u\x{0}+e^{-\lambda_T}\bm{\epsilon}_t.
\end{equation}

Under $\x{0}$-prediction, the semi-linear
equation derived in \Cref{app:lambda-weight}
gives
\[
\frac{\dif{}}{\dif{\lambda}}
\left(\frac{z_t}{c_t}\right)
=
\frac{\alpha_t}{c_t}\mathbi{D}_{\boldsymbol\theta}.
\]
Since $\alpha_t/c_t
=e^{\lambda_T}\dif{u}/\dif{\lambda}$,
the rescaled state satisfies
\begin{equation}
\label{eq:y-ode}
\frac{\dif{y}}{\dif{u}}
=\mathbi{D}_{\boldsymbol\theta}.
\end{equation}

\paragraph{Changing the prediction parametrization.}
Consider the prediction target
$\mathbf{P}=w\x{0}+m\bm{\epsilon}_t$,
with constant coefficients $w>0$ and $m\leq 0$.
Eliminating $\bm{\epsilon}_t$ using
\Cref{eq:y-posterior} gives
\begin{align*}
\mathbf{P}
&=w\x{0}+me^{\lambda_T}(y-u\x{0})\\
&=w(1-\nu u)\x{0}+w\nu y,
\end{align*}
where $\nu=(m/w)e^{\lambda_T}$.
The corresponding data prediction is therefore
\[
\mathbi{D}_{\boldsymbol\theta}
=
\frac{\mathbf{P}_{\boldsymbol\theta}-w\nu y}
{w(1-\nu u)}.
\]
Substituting into \Cref{eq:y-ode} yields
\begin{equation}
\label{eq:constant-mixing-ode}
\frac{\dif{y}}{\dif{u}}
=
\underbrace{\frac{-\nu}{1-\nu u}}_{L(u)}y
+
\underbrace{\frac{1}{w(1-\nu u)}}_{N(u)}
\mathbf{P}_{\boldsymbol\theta}.
\end{equation}

\paragraph{The induced weight.}
Since $\nu$ is constant,
$\Lambda(u)=\log(1-\nu u)$ is an
antiderivative of $L(u)$.
Substituting into Equation~(5) of the main
paper gives
\begin{align*}
W_u^{(y)}(u)
&=e^{\Lambda(u_b)-\Lambda(u)}N(u)\\
&=\frac{1-\nu u_b}{w(1-\nu u)^2}.
\end{align*}
By Proposition~1, recovering the original state
changes the density only by a step-dependent
constant. Thus,
\[
W_u(u)\propto\frac{1}{(1-\nu u)^2},
\]
which establishes Equation~(9) of the main paper.

\paragraph{The known endpoint.}
If the prediction target additionally contains
a term $p(u)\x{T}$ with known $p(u)$, we can subtract this term from the model prediction before applying the above derivation.
The coefficients $L(u)$ and $N(u)$, and hence the weight density, remain unchanged.
The model itself remains conditioned on $\x{T}$.

\section{The Weight under Velocity Prediction}
\label{app:vpred}

We study the prediction target
$\boldsymbol{v}_t=\alp{t}\bm{\epsilon}_t-\sig{t}\x{0}$.
Its mixing ratio varies with time, placing it outside
Proposition~2 of the main paper. We use this same
formula for both schedules and examine the effect
of normalizing the target below.

\paragraph{The induced weight.}
Let $\eta=\snr{T}>0$, $s=\sqrt{1+u^2}$, and
$H(u)=1+\eta u s$. Since $\alp{t}/\sig{t}=\sqrt{\eta}\,s$,
the mixing ratio is $\nu(u)=-\eta s$.
Using the rescaled state $y$ from \Cref{app:xT},
we have $\bm{\epsilon}_t=\sqrt{\eta}(y-u\x{0})$.
Thus
\[
\boldsymbol{v}_t=\sig{t}\big(\eta s\,y-H(u)\x{0}\big).
\]
Let $\boldsymbol{v}_{\boldsymbol\theta}$ denote the
predicted velocity. Substituting the corresponding
data prediction into $\dif{y}/\dif{u}=\mathbi{D}_{\boldsymbol\theta}$
gives
\[
\frac{\dif{y}}{\dif{u}}
=\underbrace{\frac{\eta s}{H(u)}}_{L(u)}y
-\frac{1}{\sig{t}H(u)}\boldsymbol{v}_{\boldsymbol\theta}.
\]
The source coefficient is $N(u)=-1/(\sig{t}H(u))$.
For a fixed step ending at $u_b$, the signed density
$W_u^{(y)}(u)=e^{\Lambda(u_b)-\Lambda(u)}N(u)$ is
therefore negative. We study its magnitude, as in
Table~2 of the main paper.

\paragraph{An elementary antiderivative.}
Write $H=H(u)$. Since $H'=\eta(1+2u^2)/s$,
\[
L(u)=\frac{H'}{2H}+\frac{\eta}{2sH}.
\]
Setting $q=u/s$ gives $\dif{q}/\dif{u}=s^{-3}$ and
$H=s^2(1+\eta q-q^2)$. It follows that
\[
\Lambda(u)=\frac12\log H+
\frac{\eta}{2}\int\frac{\dif{q}}{1+\eta q-q^2}.
\]
Completing the square and writing
$\Delta=\sqrt{\eta^2+4}$ gives, up to an additive
constant,
\begin{equation}
\label{eq:vpred-primitive}
\Lambda(u)=\frac12\log H+
\frac{\eta}{\Delta}\operatorname{arctanh}
\!\left(\frac{2q-\eta}{\Delta}\right).
\end{equation}
The argument lies in $(-1,1)$ since
$1+\eta q-q^2>0$ for $0\leq q<1$.

The derivation of $\Lambda$ uses only the ratio $\alp{t}/\sig{t}$,
so the same formula holds for any positive schedule
coefficients with $u$ as a valid coordinate.

\paragraph{Monotonicity.}
Write $M(u)=|W_u^{(y)}(u)|$.
The step endpoint $u_b$ contributes only a constant
factor, so we can study the shape over all $u>0$.
Recovering $z_{t_b}$ multiplies $M$ by the positive
constant $e^{\lambda_T}c_{t_b}$, preserving monotonicity.
Since $M=e^{\Lambda(u_b)-\Lambda(u)}/(\sig{t}H)$,
\begin{equation}
\label{eq:vpred-slope}
\frac{\dif{\log M}}{\dif{u}}
=-\frac{\dif{\log\sig{t}}}{\dif{u}}
-\frac{\eta s}{H}-\frac{H'}{H}.
\end{equation}
The first term depends on how the schedule scales
the data and noise at a given SNR.

\paragraph{Variance-preserving (VP) diffusion.}
Since $\alp{t}^2+\sig{t}^2=1$, we have
$\sig{t}=(1+\eta s^2)^{-1/2}$. Hence
\[
-\frac{\dif{\log\sig{t}}}{\dif{u}}
=\frac{\eta u}{1+\eta s^2}<\frac{\eta s}{H},
\]
where $u<s$ and $H<1+\eta s^2$.
As $H'>0$, \cref{eq:vpred-slope} implies that
$M$ decreases strictly with $u$.

\paragraph{Variance-exploding (VE) diffusion.}
Here $\alp{t}=1$, so $\eta=1/\sig{T}^2$ and
$\sig{t}=\sig{T}/s$. Substitution into
\cref{eq:vpred-slope} gives
\[
\frac{\dif{\log M}}{\dif{u}}
=\frac{s}{H}\left(\frac{u}{(1+u^2)^{3/2}}-2\eta\right).
\]
The function $u/(1+u^2)^{3/2}$ increases to
$2/(3\sqrt{3})$ at $u=1/\sqrt{2}$ and then
decreases to zero. Thus $M$ decreases strictly
over the full range $u>0$ if and only if
$\sig{T}\leq 3^{3/4}$.
At equality the derivative vanishes at just one point.
For larger $\sig{T}$, $M$ first decreases, then
increases, and finally decreases again.
For example, with $\sig{T}=80$, the local minimum
and maximum occur at $u\approx 3.125\times10^{-4}$
and $u\approx 56.56$, respectively.
A truncated sampling interval may exclude either
turning point.

\paragraph{Effect of target normalization.}
At a fixed SNR, the velocity coefficients under VP
and VE differ only by a common factor. Let $R_t=\sqrt{\alp{t}^2+\sig{t}^2}$ and consider
$\widehat{\boldsymbol{v}}_t=\boldsymbol{v}_t/R_t$.
This leaves $L$ unchanged and multiplies $N$ by
$R_t$. The new magnitude is therefore
\[
\widehat M(u)=R_t M(u)
=e^{\Lambda(u_b)-\Lambda(u)}
\frac{\sqrt{1+\eta s^2}}{H}.
\]
This is precisely the VP expression at the same
$\eta$, so $\widehat M$ decreases strictly for
any schedule satisfying the assumptions above.
Under VP, $R_t=1$ and the two targets coincide.
The change in weight exactly cancels the rescaling
of the target in the integrand.

\paragraph{Large-$u$ behavior.}
For both VP and VE, $\sig{t}\sim 1/(\sqrt{\eta}\,u)$
as $u\to\infty$. Since $H\sim\eta u^2$ and $q\to1$,
$e^{-\Lambda(u)}$ and $|N(u)|$ each decay as $u^{-1}$.
Thus $M$ decays as $u^{-2}$ in both cases, matching
the rate for noise prediction.

\paragraph{Numerical check.}
For the VP schedule in \Cref{app:setup}, we used
Simpson's rule to integrate
$\dif{\Lambda}/\dif{\log u}=uL(u)$ on $10{,}001$
points uniformly spaced in $\log u$ over the range
corresponding to $10^{-4}\leq t\leq 0.9999$.
With $u_b$ fixed at the largest grid value, the
weight magnitude decreased on every interval
as $u$ increased.

\section{Node Placement and Quadrature Sensitivity}
\label{app:conditioning}

We examine the two HOBS-3 placements in Table~3 of the
main paper. Both use fractions $0$, $0.30$, and $0.60$
of each interior step, measured in $\lambda$ or $u$.
Both fit a quadratic in $\tau=\log u$.

\paragraph{Node separation.}
Let $\rho_j=(\tau_j-\tau_a)/h$ denote the position
of node $j$ in the interpolation coordinate, where
$h=\tau_b-\tau_a$ and $\rho_1=0$.
The quadratic fit divides by
$d=\rho_2\rho_3(\rho_3-\rho_2)$.
We checked all $21$ interior steps across the six
attainable budgets from $5$ to $20$ NFE using the
schedules in \Cref{app:setup}. To three decimal places,
$d$ ranges from $0.054$ to $0.080$ for $\lambda$-uniform
placement and from $0.057$ to $0.109$ for $u$-uniform
placement. The minimum values of
$\min(\rho_2,\rho_3-\rho_2)$ are $0.106$ and $0.068$,
respectively.

\paragraph{Sensitivity to errors in the denoiser values.}
To see how the final update combines the three
predictions, we collect the coefficients of
$K_1,K_2,K_3$ in Equation~(10) of the main paper
with $\gamma=1$. Dividing by $\Phi_0=u_b-u_a$ gives
\[
\frac{1}{\Phi_0}\sum_{n=0}^2\Phi_n C_n
=\sum_{j=1}^3\omega_j K_j.
\]
Here $\omega_j$ is the integral of the $j$-th
Lagrange basis polynomial in $\tau$ against
$\dif{u}/\Phi_0$ over the step.
The weights sum to one. If each supplied prediction
changes by at most $\varepsilon$ in norm, then
\[
\left\|\sum_{j=1}^3\omega_j\,\delta K_j\right\|
\leq \varepsilon\|\boldsymbol{\omega}\|_1,
\qquad
\|\boldsymbol{\omega}\|_1=\sum_{j=1}^3|\omega_j|.
\]
The factor $P\Phi_0$ in the state update is the same
for both placements on each step.

\begin{table}[t]
  \centering\small
  \begin{tabular}{@{}clccc@{}}
    \toprule
    Step & Placement & $s_2$ & $s_3$ & $\|\boldsymbol{\omega}\|_1$ \\
    \midrule
    1 & $\lambda$-uniform & $5.0\!\times\!10^{-1}$ & $2.0\!\times\!10^{-1}$ & $1.90$ \\
    1 & $u$-uniform       & $2.0\!\times\!10^{-1}$ & $8.6\!\times\!10^{-2}$ & $1.00$ \\
    \midrule
    2 & $\lambda$-uniform & $8.0\!\times\!10^{-3}$ & $1.3\!\times\!10^{-3}$ & $4.28$ \\
    2 & $u$-uniform       & $9.2\!\times\!10^{-4}$ & $2.6\!\times\!10^{-4}$ & $1.00$ \\
    \bottomrule
  \end{tabular}
  \caption{\textbf{HOBS-3 at $8$ NFE.} The two intermediate
  evaluation times and the worst-case amplification of
  errors in the supplied denoiser values by the normalized
  quadrature rule.}
  \label{tab:cond}
\end{table}

At $8$ NFE, all three normalized weights are positive
for $u$-uniform placement on both steps, giving
$\|\boldsymbol{\omega}\|_1=1$ (\Cref{tab:cond}).
The $\lambda$-uniform rule has a negative weight on
$K_2$ in both steps and a larger amplification factor.
The $u$-uniform rule therefore has the smaller bound
on both steps despite its higher FID.
This bound treats the three predictions as given.
\Cref{app:diagnostics} examines errors in the intermediate
states used to obtain $K_2$ and $K_3$.

\begin{figure}[t]
  \centering
  \includegraphics[width=0.95\columnwidth]{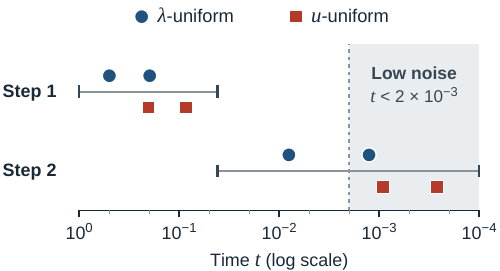}
  \caption{\textbf{Intermediate evaluations of HOBS-3 at $8$ NFE.}
  Each bar spans one interior step. The markers show the
  evaluation times $s_2$ and $s_3$ from \Cref{tab:cond}.
  The shaded region ($t<2\times10^{-3}$) accounts for
  $4.7\%$ to $8.1\%$ of the total denoiser variation
  across benchmarks (Table~2 of main paper).}
  \label{fig:nodes}
\end{figure}

\paragraph{Choice of the low-noise cutoff.}
On the second interior step, $u$-uniform placement
puts both intermediate evaluations in the shaded
region of \Cref{fig:nodes}, whereas $\lambda$-uniform
placement puts only the later evaluation $s_3$ there.
Since the $\x{0}$-prediction density is constant in $u$,
the share of its weight below a cutoff $t_c$ is
\[
\frac{u(t_{\min})-u(t_c)}
     {u(t_{\min})-u(t_{\max})}.
\]
For $t_c=10^{-3},\,2\times10^{-3},\,10^{-2}$,
the shares are $68.5\%$, $77.9\%$, and $90.5\%$,
respectively.

\section{Interior Convergence Order of HOBS-3}
\label{app:hobs-interior-order}

Both choices of node ratios in Section~5 of the main
paper integrate the fitted quadratic exactly. The
denoiser values used to fit it, however, depend on
predicted intermediate states. We show that the
position of the third node determines whether the
leading error from the second prediction cancels.

\paragraph{Setting.}
We take $\gamma=1$ and fix a compact interval away
from the bridge endpoints. Assume that the schedule
and denoiser have bounded derivatives through order
three near the solution and that the coordinate
changes are smooth and nonsingular.
Set $P(t)=e^{\lambda_T}c_t$. Using the rescaling
in \Cref{app:xT}, we obtain
\[
y=\frac{\x{t}-a_t\x{T}}{P(t)},\qquad
\frac{\dif{y}}{\dif{\tau}}=e^\tau F(\tau,y),
\]
where $\tau=\log u$ and $F$ evaluates the denoiser
at $\x{t}=a_t\x{T}+P(t)y$ with conditioning image $\x{T}$.
Write $g(\tau)=F(\tau,y(\tau))$ along the exact
solution and $h=\tau_b-\tau_a$.

For fixed fractions $0<r_2<r_3<1$ in $\lambda$,
the corresponding fractions in $\tau$ satisfy
\[
\rho_j=\frac{\tau_j-\tau_a}{h}=r_j+O(h),
\qquad j=2,3.
\]
This follows by Taylor expansion of $\tau(\lambda)$
at $\lambda_a$. In particular, the normalized nodes
remain separated as $h\to0$.

\paragraph{Errors in the intermediate states.}
Start the step at $y_a=y(\tau_a)$, so $K_1=g(\tau_a)$.
Let $Y_j$ be the predicted state in the rescaled
coordinate and $K_j=F(\tau_j,Y_j)$.
The stage equations in Section~5 become
\begin{align*}
Y_2 &= y_a+\Phi_{0,2}K_1,\\
Y_3 &= y_a+\Phi_{0,3}K_1
       +\Phi_{1,3}\frac{K_2-K_1}{\rho_2 h}.
\end{align*}
The second stage holds the denoiser fixed at $K_1$.
Subtracting the exact integral gives
\begin{align*}
Y_2-y(\tau_2)
&=\int_{\tau_a}^{\tau_2}e^\tau
   \big(g(\tau_a)-g(\tau)\big)\,\dif{\tau}\\
&=-\frac{u_a r_2^2 h^2}{2}g'(\tau_a)+O(h^3).
\end{align*}
Thus $K_2-g(\tau_2)=O(h^2)$.
The slope used in $Y_3$ differs from $g'(\tau_a)$
by $O(h)$, and $\Phi_{1,3}=O(h^2)$.
Integrating the linear approximation therefore gives
$Y_3-y(\tau_3)=O(h^3)$ and $K_3-g(\tau_3)=O(h^3)$.

\paragraph{How the second evaluation enters the update.}
With exact denoiser values, the quadratic interpolation
error is $O(h^3)$, giving an integrated error of $O(h^4)$.
The error in $K_3$ also contributes only $O(h^4)$
because its coefficient is $O(h)$.
It remains to compute the coefficient of $K_2$.

Using the normalized weights of \Cref{app:conditioning}
and writing $v=(\tau-\tau_a)/h$, we obtain
\begin{align*}
\Phi_0\omega_2
&=u_a h\int_0^1 e^{hv}
  \frac{v(\rho_3-v)}{\rho_2(\rho_3-\rho_2)}\,\dif{v}\\
&=u_a h\left(\frac{3r_3-2}{6r_2(r_3-r_2)}
   +O(h)\right).
\end{align*}
Let $\beta_2=(3r_3-2)/(6r_2(r_3-r_2))$.
Expanding $K_2$ in its state argument gives the
local error of the numerical update $Y_b$,
\[
Y_b-y(\tau_b)
=-\frac{u_a^2 r_2^2\beta_2}{2}h^3
  \,\partial_y F(\tau_a,y_a)\,g'(\tau_a)+O(h^4).
\]
For $(r_2,r_3)=(0.30,0.60)$, $\beta_2=-10/27$,
so the cubic term is generally nonzero.
For $r_3=2/3$, including $(1/3,2/3)$,
$\beta_2=0$ and the local error is $O(h^4)$.
The coefficient $\Phi_0\omega_2$ is
$O(h^2)$ in this case and can still be nonzero at finite $h$.

\paragraph{Accumulation over interior steps.}
The separated nodes give $O(h)$ coefficients for
the denoiser values in each stage and the final update.
Bounded $\partial_y F$ therefore gives a one-step
Lipschitz bound $1+Ch$, with $C$ independent of $h$.
Over a fixed interval the product of these bounds
remains bounded. Starting from the same state and
writing $h_{\max}$ for the largest step width, the
accumulated errors are $O(h_{\max}^2)$ for
$(0.30,0.60)$ and $O(h_{\max}^3)$ for $(1/3,2/3)$.
Since $P(t)$ is bounded above and below by positive
constants, these orders also hold in the original state.

These orders are attained even in scalar examples.
For $F(\tau,y)=y$ with $y_a>0$, the first pair
gives a leading local error $u_a^3y_a h^3/60$.
For $F(\tau,y)=\tau^3$, the second pair gives
$-u_a h^4/36$ by integrating the cubic interpolation
remainder. In each example the leading errors have
the same sign and accumulate on a uniform grid.

These results concern the interior steps only.
They exclude stochastic initialization and the final
Euler step. At $8$ NFE, $(0.30,0.60)$ gives lower
FID on all benchmarks (Section~6.4 of main
paper), which motivates our choice at this budget.

\section{Full Ablation Results}
\label{app:ablations}

\Cref{tab:ablation} reports the node-ratio comparisons
from Section~6.4 of the main paper and a separate
experiment varying $\gamma$ for HOBS-2.
The ratios specify the positions of the intermediate
evaluations as fractions of the step in $\lambda$.

\begin{table}[t]
  \centering\small
  \setlength{\tabcolsep}{3pt}
  \begin{tabular}{@{}ccc rrrr@{}}
    \toprule
    $k$ & $\gamma$ & Node ratios & E2H & DIODE & F2C & CelebA \\
    \midrule
    $2$ & $1$ & $0.6$                       & 1.01 & 2.76 & 2.57 & 46.71 \\
    $2$ & $1$ & $\boldsymbol{0.5}$          & 0.99 & 2.58 & 2.04 & 44.48 \\
    $2$ & $2$ & $0.6$                       & 0.73 & 2.27 & 1.74 & 37.82 \\
    \midrule
    $3$ & $1$ & $\boldsymbol{(0.30,0.60)}$  & 0.61 & 2.22 & 1.00 & 38.14 \\
    $3$ & $1$ & $(1/3,2/3)$                 & 0.70 & 2.24 & 1.23 & 40.45 \\
    \bottomrule
  \end{tabular}
  \caption{\textbf{FID at $8$ NFE on the Karras schedule.}
  Bold ratios mark the configurations used in the main
  comparisons. Rows 1 and 3 isolate the effect of $\gamma$
  at $r_2=0.6$.}
  \label{tab:ablation}
\end{table}

\paragraph{Node selection.}
With $\gamma=1$, we compared two configurations per
sampler and chose the same ratios for all four benchmarks.
For HOBS-2, $r_2=0.5$ reduces FID by $2.0\%$ to
$20.6\%$ relative to $r_2=0.6$.
For HOBS-3, $(r_2,r_3)=(0.30,0.60)$ reduces FID
by $0.9\%$ to $18.7\%$ relative to $(1/3,2/3)$,
even though the latter has higher interior convergence
order (\Cref{app:hobs-interior-order}).

Each selected configuration gives lower FID on every
benchmark. To check selection stability, we omitted each
benchmark in turn. Both choices stayed the same in all
four cases. All four benchmarks informed the original
selection, so none served as an independent validation set.

\paragraph{Comparison with DBMSolver.}
DBMSolver and HOBS-2 use the same first-order update
to predict the state at the intermediate node.
DBMSolver then fits a line through the two denoiser
predictions in $\lambda$, while HOBS-2 ($\gamma=1$)
fits a line in $\tau=\log u$.
Even with identical nodes, integrating these lines
generally gives different weights to the two predictions.

\paragraph{Effect of $\gamma$ in HOBS-2.}
At fixed $r_2=0.6$, increasing $\gamma$ from $1$ to $2$
reduces FID by $17.8\%$ to $32.3\%$ across the four
benchmarks. The configuration with $r_2=0.6$ and
$\gamma=2$ also achieves $4.6\%$ to $15.1\%$ lower FID
than DBMSolver at $8$ NFE (Table~4 of the main paper).

To see how $\gamma$ changes the update, write the quadrature term in Eq.~(10) of the main paper before multiplication by $P$ as
\[
Q_\gamma=\Phi_0 K_1+\gamma\Phi_1 C_1,
\qquad C_1=\frac{K_2-K_1}{\tau_2-\tau_a}.
\]
With $\gamma=1$, the rule integrates the fitted line
exactly. Under the assumptions of
\Cref{app:hobs-interior-order}, the slope satisfies
$C_1=g'(\tau_a)+O(h)$, so the local error is $O(h^3)$.
Setting $\gamma=2$ adds
\[
Q_2-Q_1=\Phi_1 C_1
=\frac{u_a h^2}{2}g'(\tau_a)+O(h^3).
\]
This term generally reduces the interior convergence
order from two to one. We retain $\gamma=1$ in the main
comparisons to preserve second-order accuracy for HOBS-2.

\section{Experimental Setup}
\label{app:setup}

\subsection{Sampling and Evaluation}

\paragraph{Schedules and settings.}
On each benchmark, we use the same released DDBM
checkpoint~\citep{ddbm} for all samplers.
The variance-preserving noise schedule has
$\beta(t)=0.1+2t$ and $T=1$.
We use the Karras schedule~\citep{karrasedm} with
$\rho=7$ from $t_{\max}=0.9999$ to $t_{\min}=10^{-4}$.
The number of steps depends on the sampler and the
evaluation budget.

For HOBS-2, HOBS-3, and HOBS-4, respectively, the
interior nodes lie at fractions $0.5$, $(0.30,0.60)$,
and $(0.25,0.50,0.75)$ of each step in $\lambda$.
We use $\gamma=1$ and the same ratios on all four
benchmarks. \Cref{app:ablations} describes how we
selected the ratios for HOBS-2 and HOBS-3.

\paragraph{Initialization and cost.}
Given the conditioning image $\x{T}$, each sampler
takes one stochastic step from $T$ to $t_{\max}$
using Equation~(3) of the main paper.
For each input, we match the seed for the Gaussian
noise in this step across samplers.
All subsequent updates are deterministic.

HOBS and both DBMSolver variants finish with an Euler
step from $t_{\min}$ to $0$.
For HOBS-$k$, each endpoint step costs one denoiser
evaluation and each interior step costs $k$.
A run with $N$ steps thus costs $2+k(N-2)$ evaluations.
At $8$ NFE, DBMSolver takes three interior steps,
while DBMSolver-3 and HOBS-3 take two each.
DBIM-3 uses one new evaluation per step after
initialization, giving seven further steps at $8$ NFE.
Its final step holds the denoiser prediction constant
and ends at $t_{\min}$.

\paragraph{DBMSolver-3.}
Our extension uses the same node fractions in $\lambda$
as HOBS-3. It fits the quadratic in $\lambda$ and
evaluates $\Phi^\lambda_0=u_b-u_a$ exactly.
For $\Phi^\lambda_1$ and $\Phi^\lambda_2$, it applies
$64$-point Gauss--Legendre quadrature in $u$ to
Equation~(7) of the main paper.
These quadrature points require no denoiser evaluations.
When predicting the third stage, DBMSolver-3 scales
the slope through the first two predictions by
$\kappa=2(r_3-r_2)/[r_3(2-3r_2)]=10/11$.
Thus, DBMSolver-3 and HOBS-3 differ in both the
interpolation coordinate and the third-stage predictor.

\paragraph{Evaluation.}
We compute FID using the code released by \citet{ddbm}
and the same training-split reference statistics for
all samplers on each benchmark.
We compute LPIPS, MSE, and SSIM between each generated
image and its paired target.
Experiments used four NVIDIA A100 GPUs ($80$\,GB each)
with Ubuntu 24.04, PyTorch 2.12.1, and CUDA 13.0.

\subsection{Results Across Seeds}
\label{app:seed-results}

\begin{table*}[t]
  \centering\small
  \begin{tabular*}{\textwidth}{@{\extracolsep{\fill}}llccrrrr@{}}
    \toprule
    Benchmark & Sampler & Seeds & FID $\downarrow$ & LPIPS $\downarrow$
    & MSE $\downarrow$ & SSIM $\uparrow$ & Time (min) \\
    \midrule
    E2H & DBIM-3 & $2809$ & $0.785$ & $0.09922$ & $0.004550$ & $0.90351$ & --- \\
     & DBMSolver & $0,42,2809$ & $0.859 \pm 0.002$ & $0.09518$ & $0.004629$ & $0.90355$ & $7.310$ \\
     & DBMSolver-3 & $0,42,2809$ & $0.630 \pm 0.001$ & $0.09983$ & $0.005206$ & $0.89672$ & $7.214$ \\
     & HOBS-3 & $0,42,2809$ & $0.617 \pm 0.001$ & $0.09868$ & $0.005150$ & $0.89743$ & $7.221$ \\
    \midrule
    DIODE & DBIM-3 & $0,42,2809$ & $2.572 \pm 0.020$ & $0.20077$ & $0.015783$ & $0.68998$ & --- \\
     & DBMSolver & $0,42,2809$ & $2.380 \pm 0.012$ & $0.19516$ & $0.016675$ & $0.69217$ & $8.773$ \\
     & DBMSolver-3 & $0,42,2809$ & $2.343 \pm 0.011$ & $0.20071$ & $0.017867$ & $0.67733$ & $8.485$ \\
     & HOBS-3 & $0,42,2809$ & $2.229 \pm 0.011$ & $0.19841$ & $0.018403$ & $0.67763$ & $8.427$ \\
    \midrule
    F2C & DBIM-3 & $2809$ & $1.866$ & $0.12715$ & $0.010090$ & $0.83810$ & --- \\
     & DBMSolver & $0,42,2809$ & $1.892 \pm 0.021$ & $0.12280$ & $0.010707$ & $0.83842$ & $5.350$ \\
     & DBMSolver-3 & $0,42,2809$ & $1.362 \pm 0.001$ & $0.12886$ & $0.010847$ & $0.83029$ & $5.177$ \\
     & HOBS-3 & $0,42,2809$ & $1.006 \pm 0.004$ & $0.12579$ & $0.011433$ & $0.82971$ & $5.274$ \\
    \midrule
    CelebAMask-HQ & DBIM-3 & $2809$ & $46.091$ & $0.45518$ & $0.230510$ & $0.23129$ & --- \\
     & DBMSolver & $0,42,2809$ & $41.386 \pm 0.007$ & $0.45417$ & $0.230944$ & $0.23064$ & $12.654$ \\
     & DBMSolver-3 & $0,42,2809$ & $39.675 \pm 0.119$ & $0.45414$ & $0.231403$ & $0.22669$ & $12.327$ \\
     & HOBS-3 & $0,42,2809$ & $38.055 \pm 0.043$ & $0.45300$ & $0.231633$ & $0.22623$ & $12.244$ \\
    \bottomrule
  \end{tabular*}
  \caption{\textbf{Image quality and generation time at $8$ NFE on the Karras schedule.}
  We report mean FID with sample standard deviation across repeated
  runs and mean LPIPS, MSE, and SSIM for the listed seeds.
  Time is the mean total generation time per benchmark over
  seeds $0$ and $42$.}
  \label{tab:seed-results}
\end{table*}

\paragraph{Variation across seeds.}
At $8$ NFE, HOBS-3 reduces FID by $6.7\%$ to $47.4\%$
relative to the stronger published baseline on each
benchmark and by $3.2\%$ to $26.5\%$ relative to
DBMSolver-3 (Table~4 of the main paper).

\Cref{tab:seed-results} examines how consistently
these gains hold across random seeds.
HOBS-3 achieves lower FID than both DBMSolver variants
in all $12$ combinations of benchmark and seed.
It also achieves lower FID than DBIM-3 in every
matched comparison.

On DIODE, subtracting the FID of HOBS-3 from that of
DBMSolver gives $0.1509$, $0.1474$, and $0.1524$ for
seeds $0$, $42$, and $2809$, respectively.
The mean difference is $0.1502$ with an exploratory
$95\%$ paired $t$-interval of $[0.144,0.157]$.
This interval estimates uncertainty in the mean gap
across noise seeds with the checkpoint and evaluation
set held fixed.

\paragraph{Paired image metrics.}
HOBS-3 has lower LPIPS than DBMSolver-3 in all $12$
matched pairs. It also has lower mean MSE on E2H
and higher mean SSIM on E2H and DIODE.
The original DBMSolver has lower mean MSE and higher
mean SSIM than HOBS-3 on all four benchmarks.

\paragraph{Generation time.}
Each timed run generates $138{,}567$ images on
Edges2Handbags, $16{,}502$ on DIODE, $10{,}000$ on
Face2Comics, or $24{,}183$ on CelebAMask-HQ.
Relative to DBMSolver-3, mean generation time for
HOBS-3 differs by less than $2\%$ on each benchmark.
The largest difference occurs on Face2Comics, where
HOBS-3 takes $1.88\%$ longer.

\paragraph{Face2Comics at $14$ NFE.}
With seed $0$, HOBS-3 achieves lower FID than HOBS-4
($0.907$ vs.\ $1.012$), but higher LPIPS
($0.12488$ vs.\ $0.12420$), higher MSE
($0.01190$ vs.\ $0.01120$), and lower SSIM
($0.8285$ vs.\ $0.8323$).

\section{Diagnostic Protocols}
\label{app:diagnostics}

\paragraph{Denoiser variation (Section~4.2).}
For each benchmark, we record denoiser outputs at
$128$ points uniformly spaced in $\lambda$ between
$t_{\max}$ and $t_{\min}$.
We exclude the initial prediction at $T$ and track
the same $4096$ randomly selected output coordinates
(channel and pixel location) across times and images
in the batch.
For the variation analysis, we estimate the derivative
with respect to $\tau=\log u$ by finite differences and
discard the first estimate to reduce boundary effects.
At each remaining time, we take the elementwise absolute
value of the derivative and average over the sampled
positions and the batch.
We integrate this average over $\tau$ in the region
$t<2\times10^{-3}$ and divide by its integral over the
full retained trajectory, obtaining the variation shares (Table~2 of main).

We used a batch size of $96$ on DIODE and sizes ranging
from $16$ to $256$ on the other benchmarks.
The shares varied by less than one percentage point
across the batch sizes tested.
We compute the weight shares analytically by integrating
$|W_u|$, which is constant for $\x{0}$-prediction and
proportional to $u^{-2}$ for noise prediction.

\paragraph{Quadrature error (Section~4.3).}
To isolate the effect of node placement on quadrature,
we use recorded trajectories from Face2Comics and
CelebAMask-HQ.
We fit a polynomial to the values at the selected nodes
and compare its weighted integral with a reference
computed by dense numerical quadrature on the same
trajectory.
We repeat this procedure for $\lambda$-uniform and
weight-quantile placement.

Weight-quantile placement divides each step into
intervals of equal weight.
For the density in Equation~(9) of the main paper,
the cumulative weight from $u_a$ to $u$ is proportional to
\[
F_\nu(u)-F_\nu(u_a),
\qquad F_\nu(u)=\frac{u}{1-\nu u}.
\]
Thus, equal increments in $F_\nu$ give equal weight
to each interval. For $\x{0}$-prediction, $\nu=0$
and $F_0(u)=u$.
Across two benchmarks, $k\in\{2,3\}$, and five mixing
ratios $\nu$, weight-quantile placement gives smaller
quadrature error in all $20$ settings, by a factor of
up to $26$.

\paragraph{Intermediate-state errors (Section~4.3).}
During sampling, HOBS-3 must predict the states at
which it evaluates the denoiser.
For each input, we start both $8$-NFE runs and a
$128$-step reference trajectory from the same initial
state. The two runs use the node fractions
$(0,0.30,0.60)$ in $\lambda$ or $u$, as in Table~3
of the main paper.
At each of the two intermediate times $s_2$ and $s_3$
per step, we compare the predicted state with the
reference state obtained by linear interpolation
in $\lambda$.

\Cref{tab:stage} summarizes the errors over the four
intermediate states per sample.
Since the two placements evaluate the denoiser at
different times, we also compare the closest pair of
evaluation times in each interior step.
In both steps, this pairs $s_2$ under $u$-uniform
placement with $s_3$ under $\lambda$-uniform placement
(\Cref{tab:cond}).
This comparison also involves different predictors.
The prediction at $s_2$ uses only $K_1$, while that
at $s_3$ uses both $K_1$ and $K_2$.

\begin{table}[t]
  \centering\small
  \begin{tabular}{@{}lccccc@{}}
    \toprule
    & & \multicolumn{2}{c}{Aggregate}
      & \multicolumn{2}{c}{Nearby times} \\
    \cmidrule(lr){3-4}\cmidrule(l){5-6}
    Task & $n$ & Median & $R>1$ & Step 1 & Step 2 \\
    \midrule
    E2H   & $256$ & $2.0$  & $100\%$ & $2.5$ & $2.2$ \\
    DIODE & $64$  & $2.0$  & $100\%$ & $2.3$ & $2.1$ \\
    F2C   & $64$  & $0.65$ & $0\%$   & $1.0$ & $0.9$ \\
    \bottomrule
  \end{tabular}
  \caption{\textbf{Intermediate-state errors at $8$ NFE.}
  Ratios above one indicate larger errors under
  $u$-uniform placement. For each sample, $R$ is the
  ratio of aggregate errors ($u$-uniform divided by
  $\lambda$-uniform). We report the median $R$, the
  fraction of samples with $R>1$, and the error ratios
  near $t=0.2$ and $t=10^{-3}$.}
  \label{tab:stage}
\end{table}

On Edges2Handbags and DIODE, $u$-uniform placement
gives larger aggregate errors on every sample.
The same trend holds at nearby times.
The relative state deviation under $\lambda$-uniform
placement is $2.4\%$ on Edges2Handbags and $49\%$
on Face2Comics.
On Face2Comics, switching to $u$-uniform placement
gives a median aggregate error ratio of $0.65$ and
ratios of $1.0$ and $0.9$ at nearby times, even though
FID increases by $311\%$ (Table~3 of the main paper).

\paragraph{Interpolation basis (Section~4.4).}
For Edges2Handbags and DIODE, each sampled output
coordinate in each image gives one scalar trajectory.
On each benchmark, we shuffle these trajectories
(seed $0$), use the first $4000$ to fit the basis,
and reserve the next $1000$ for evaluating quadrature
error. Each window starts at the $33$rd of the $128$
grid points and ends at the first point that reaches
the target width in $\tau=\log u$.

We compare polynomials of degree at most $k-1$ with a fitted basis of dimension $k$.
Within each window, we subtract each fitting trajectory's
temporal mean and stack the centered trajectories as
rows of a matrix.
The fitted basis consists of a constant and the first
$k-1$ right singular vectors of this matrix.
Among $k$-dimensional bases containing a constant,
this choice minimizes squared reconstruction error.
We measure explained variance by projecting the
centered fitting trajectories onto each basis.

On each held-out trajectory, we fit both approximations
by least squares at the same $k$ nodes, including both
endpoints. We space the nodes evenly by grid index
and round the indices down.
For a trajectory $d$ and its approximation $\hat d$,
the absolute quadrature error on the window is
\[
\left|\sum_i u_i\,\Delta\tau_i\,(\hat d_i-d_i)\right|.
\]
Here $\Delta\tau_i$ is the mean of the two adjacent
spacings at interior points and the single adjacent
spacing at each endpoint.
We take the median error over the held-out trajectories
separately for each basis.

\begin{table}[t]
  \centering\small
  \begin{tabular}{@{}lccc@{}}
    \toprule
    & \multicolumn{3}{c}{Target width in $\tau$} \\
    \cmidrule(l){2-4}
    Benchmark & $1.00$ & $2.00$ & $3.18$ \\
    \midrule
    DIODE          & $1.05$ & $1.60$ & $2.05$ \\
    Edges2Handbags & $1.16$ & $1.40$ & $1.60$ \\
    \bottomrule
  \end{tabular}
  \caption{\textbf{Quadrature error across interpolation bases.}
  Each entry is the median absolute error for the
  polynomial basis divided by that for the fitted basis.
  A ratio above one favors the fitted basis.}
  \label{tab:basis-gap}
\end{table}

The error ratio increases with the target width on
both benchmarks (\Cref{tab:basis-gap}).
At the widest setting, polynomials explain $97$--$98\%$
of the variance on the fitting trajectories, compared
with $99\%$ for the fitted basis.

\section{Qualitative Comparisons}
\label{app:qualitative}

\begin{figure*}[t]
  \centering
  \includegraphics[width=0.95\textwidth]{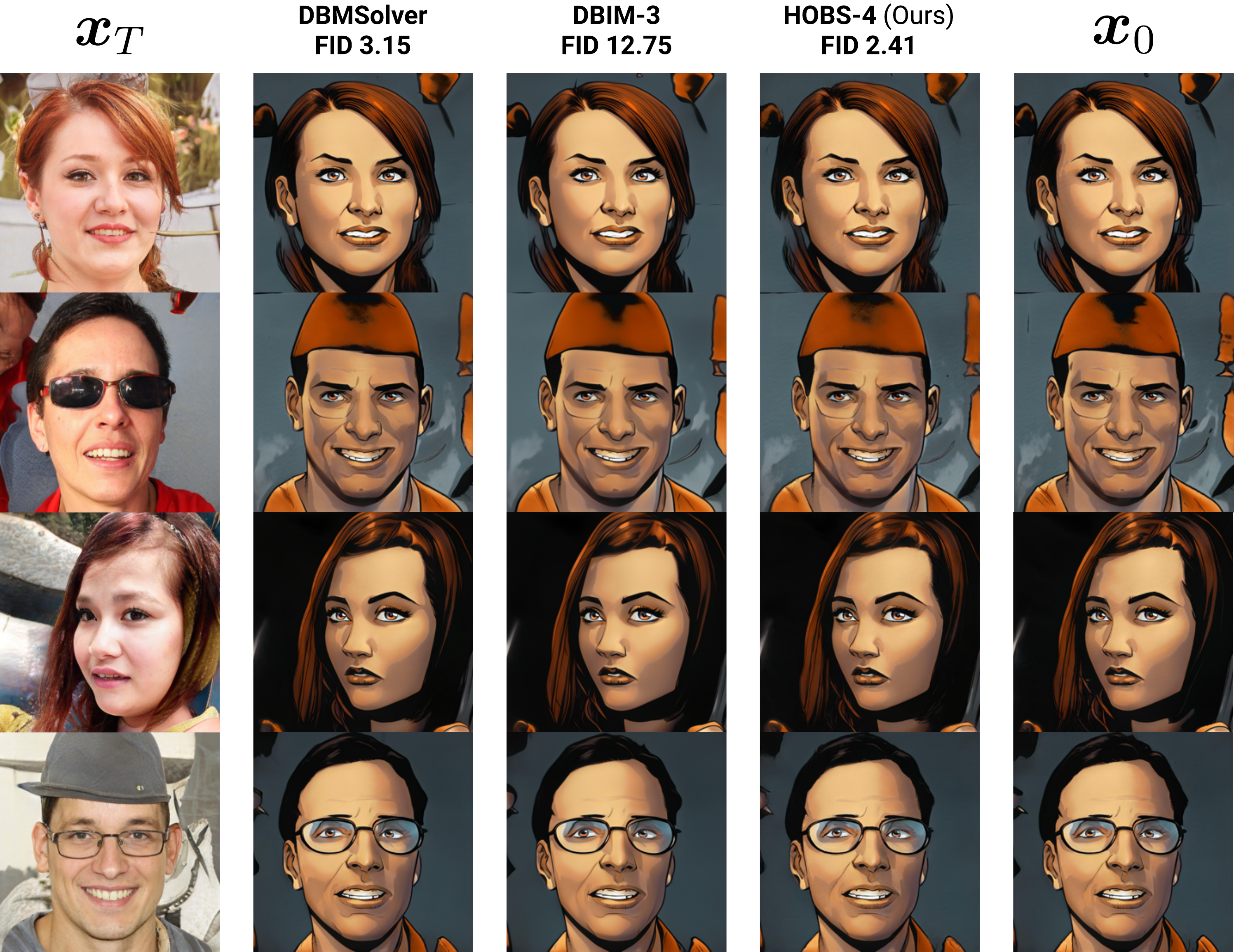}
  \caption{\textbf{Face2Comics at $6$ NFE.}
  From left to right, we show the input $\x{T}$,
  DBMSolver (FID $3.15$), DBIM-3 (FID $12.75$),
  HOBS-4 (ours, FID $2.41$), and the paired target
  $\x{0}$. All samplers use the same seed within each row.}
  \label{fig:qual-f2c}
\end{figure*}

On Face2Comics, DBIM-3 and DBMSolver have nearly
identical FID at $8$ NFE ($1.90$ and $1.91$,
respectively), but their scores diverge at $6$ NFE
(Table~5 of the main paper).
\Cref{fig:qual-f2c} compares their outputs with those
of HOBS-4 at $6$ NFE.
HOBS-4 matches this budget with one evaluation for
initialization, four for a single interior step, and
one for the final Euler step. The nearest attainable
budgets for HOBS-3 are $5$ and $8$ NFE
(\Cref{app:setup}).

\bibliography{aaai2027}